\documentclass[10pt,twocolumn,letterpaper]{article}

\usepackage[pagenumbers]{cvpr} 

\usepackage{colortbl} 
\definecolor{oursgray}{gray}{0.92} 
\newcommand{\oursgap}{1pt}
\newcommand{\oursmidrule}{\specialrule{\lightrulewidth}{\aboverulesep}{\oursgap}}
\newcommand{\oursbottomrule}{\specialrule{\heavyrulewidth}{\oursgap}{\belowbottomsep}}
\newcommand{\ourstop}{\rule{0pt}{\dimexpr\ht\strutbox+\belowrulesep-\oursgap\relax}}
\newcommand{\oursbot}{\rule[-\dimexpr\dp\strutbox+\aboverulesep-\oursgap\relax]{0pt}{\dimexpr\dp\strutbox+\aboverulesep-\oursgap\relax}}

\usepackage{pifont} 
\usepackage{multirow} 
\newcommand{\cmark}{\ding{51}}
\usepackage{cuted} 
\usepackage{tabularx}
\newcolumntype{C}[1]{%
  >{\hsize=#1\hsize\linewidth=\hsize\centering\arraybackslash}X%
}
\newcolumntype{Y}{>{\centering\arraybackslash}X}
\newcolumntype{R}{>{\raggedleft\arraybackslash}X}
\newcommand{\sig}{\rlap{$^\ast$}}
\usepackage{algorithm} 
\usepackage{algpseudocode}
\usepackage{listings} 
\lstdefinestyle{prompt}{basicstyle=\ttfamily\scriptsize, breaklines=true, breakatwhitespace=true,
  columns=fullflexible, keepspaces=true, frame=single, framesep=3pt, xleftmargin=3pt, xrightmargin=3pt,
  literate={—}{{---}}1 {–}{{--}}1}
\usepackage{currfile} 

\usepackage{caption} 

\renewcommand{\paragraph}[1]{\vspace{.1em}\noindent\textbf{#1.}}

\newcommand{\method}{STAVL-MR\xspace}  

\definecolor{cvprblue}{rgb}{0.21,0.49,0.74}
\usepackage[pagebackref,breaklinks,colorlinks,allcolors=cvprblue]{hyperref}

\def\confName{CVPR}
\def\confYear{2027}

\title{\method: Statement Verification Pretraining for Brain MRI Vision-Language Models}

\author{Hannah Yun$^{*}$  \hskip0.9em
  Hyunwoong Kim$^{*}$ \hskip0.9em
  Taejin Jeong \hskip0.9em
  Junhyun Park \hskip0.9em \\
  Mingyeong Jeon \hskip0.9em
  Seongeun Lee \hskip0.9em
  Jonggwon Park$^{\dagger}$ \\
  DEEPNOID Inc., Seoul, South Korea \\
{\tt\small \{hnyun, hwkim, tjjeong, jh\_park, christy4526, selee, jgpark\}@deepnoid.com}
}

\begin{document}
\maketitle

\renewcommand{\thefootnote}{\fnsymbol{footnote}}
\footnotetext[1]{Equal contribution.}
\footnotetext[2]{Corresponding author.}
\renewcommand{\thefootnote}{\arabic{footnote}}
\setcounter{footnote}{0}

\begin{abstract}
Brain magnetic resonance imaging (MRI) reports describe multiple findings in lengthy narratives, where subtle changes in wording can lead to substantially different clinical interpretations. However, existing image-report models exhibit limited sensitivity to these semantic differences.
In this paper, we present \textbf{\method} (\textbf{STA}tement Verification Pretraining for Brain MRI \textbf{V}ision-\textbf{L}anguage
Models), a two-stage framework that learns clinically meaningful distinctions through statement verification.
The first stage jointly trains a report latent block and statement verifier on text alone to verify report statements, single-attribute counterfactuals, and cross-report statements against a report.
The second stage employs a multi-sequence MRI encoder to predict report representations under latent alignment and supervision from the verifier, thereby preserving these clinical distinctions in visual features. We further introduce \textbf{MR-RATE-cFact}, a counterfactual zero-shot benchmark for evaluating sensitivity to changes in five clinical attributes: existence, laterality, location, signal, and size.
Across multiple datasets, \method outperforms baselines in zero-shot and downstream tasks, while analyses show improved sensitivity to subtle changes in clinical meaning.
Code is available at \url{https://github.com/deepnoid-ai/STAVL-MR}.
\end{abstract}

\section{Introduction}
\label{sec:intro}
Vision-language models (VLMs) are becoming a scalable paradigm for medical image analysis~\cite{convirt2022,chexzero2022,ctrate2026}, because radiology reports accumulate naturally in the clinical workflow, which makes large numbers of image-report pairs available without additional annotation.
Medical image datasets with paired reports have been released for chest X-ray~\cite{mimiccxr2019,chexpertplus2024}, computed tomography (CT)~\cite{ctrate2026,merlin2026} and magnetic resonance imaging (MRI)~\cite{mrrate2026}.
Such datasets have led to active research on vision-language alignment~\cite{convirt2022,ctrate2026,merlin2026,prima2026,hlip2026} and radiology report generation~\cite{r2gen2020,flamingocxr2025,ct2rep2024,autorgbrain2026,neurovfm2026}.
In particular, VLMs based on contrastive language-image pretraining (CLIP)~\cite{clip2021} enable zero-shot classification of findings from text prompts~\cite{chexzero2022,ctrate2026,hlip2026} and provide visual representations that transfer well to downstream tasks~\cite{convirt2022,gloria2021,merlin2026,prima2026}.

\begin{figure}[t]
  \centering
  \includegraphics[width=\linewidth]{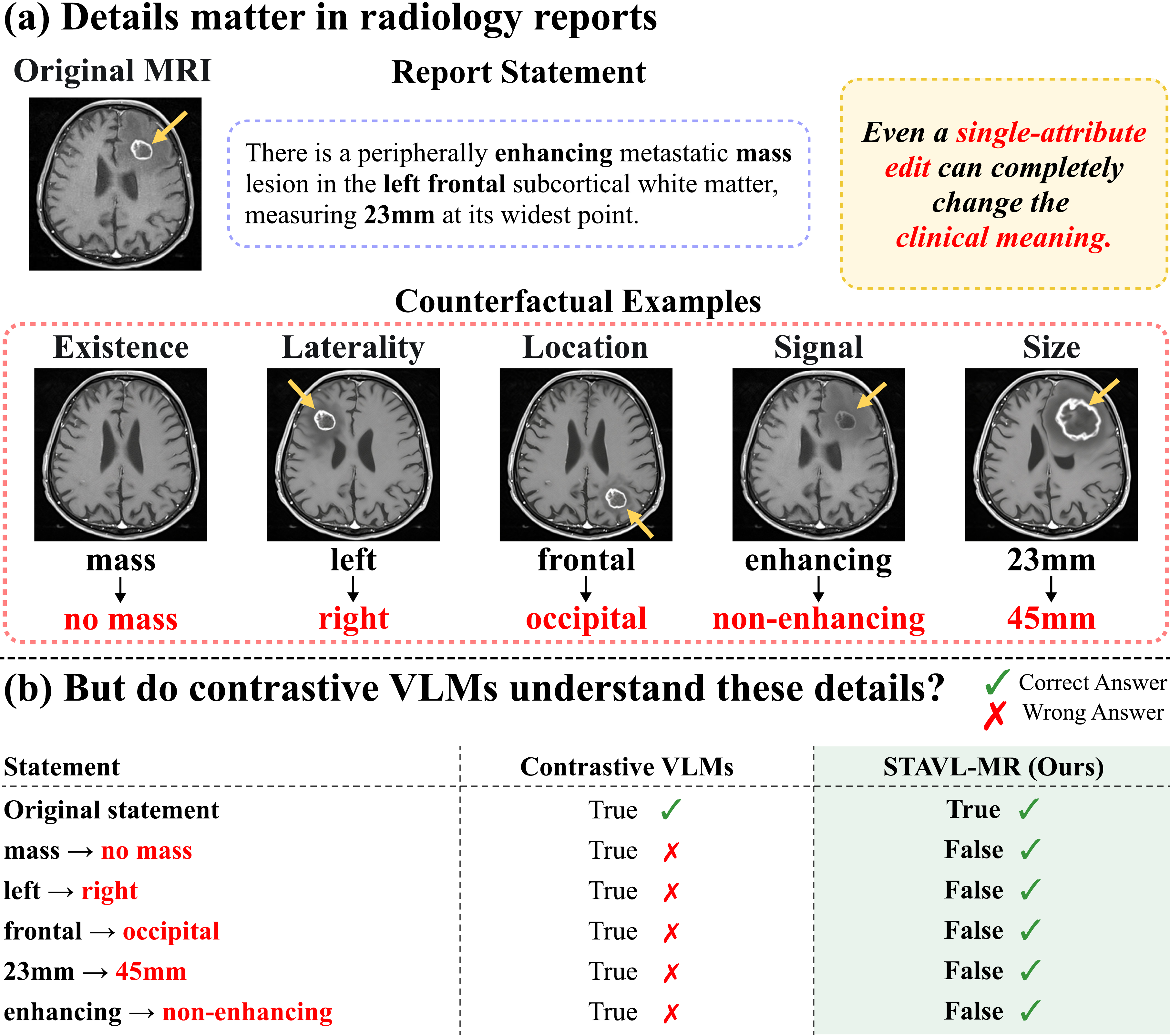}
  \caption{\method understands the details of radiology reports. (a) Small edits to statements in radiology reports lead to drastically different clinical meanings. (b) Contrastive VLMs struggle to verify the truthfulness of counterfactual statements with high textual similarity. By integrating counterfactual statements during statement verification pretraining, \method learns to correctly verify report statements and their counterfactual variants.}
  \label{fig:fig1}
\end{figure}

Beyond identifying findings, radiology reports describe their anatomical site, laterality, size, morphology and severity, and also state negative and normal findings~\cite{radgraph2021,radgraphxl2024,radspatialnet2020}.
Even changing a single word, for example ``left'' to ``right'', leaves the sentence fluent but can make it a clinically significant error~\cite{sangwaiya2009errare,radcliq2023,rexerr2025}.
Medical VLMs, however, remain insensitive to these clinically important details.
Contrastive VLMs struggle with negation~\cite{negbench2025,cxralign2025,nast2026}, and generative medical VLMs often fail when asked about the position or laterality of a finding~\cite{probmed2025,ctspatialvqa2026}.

We trace this insensitivity to how reports are used as supervision.
Existing contrastive VLMs learn by matching each study to its own report among the reports of other studies, which usually differ in many respects at once, so a few salient cues are enough to tell them apart~\cite{aro2023,bleeker2024demonstrating,fvlm2025,merlin2026}.
A statement that is wrong in a single attribute rarely appears as a negative, so contrastive VLMs often fail to recognize such an edit as false (\cref{fig:fig1}b).
This issue can be more pronounced in brain MRI, where a finding is characterized by combining its signals across multiple sequences~\cite{ellingson2015consensus,wardlaw2013neuroimaging}.
A single lengthy report thus describes many sequence-specific details of each finding~\cite{dai2024boosting,radgraphxl2024}, so each detail may contribute only weakly to the report-level training signal.

In the first stage, \emph{report-based statement verification}, we train a report latent block and a statement verifier to judge whether each statement, a sentence about the image, is true given the report.
Using an LLM, we construct a statement set for each report, in which single-detail counterfactuals and statements from other reports provide detailed supervision that report-level matching rarely offers.
In the second stage, \emph{vision-language statement verification}, we train a visual model to predict the report latents of the first stage from multi-sequence MRI.
The visual model is trained with both latent alignment and the statement verifier, enabling free-text statement verification from images at inference.

Current zero-shot evaluations mainly test whether a finding is present, and benchmarks with edited statements are limited to negation or chest X-rays~\cite{cxralign2025,nast2026}.
We introduce MR-RATE-cFact, a counterfactual zero-shot benchmark that evaluates whether a VLM can distinguish report finding statements from counterfactuals that alter a single clinical attribute: existence, laterality, location, signal, or size.
Evaluations on MR-RATE-cFact and across zero-shot and downstream tasks validate the effectiveness of \method and the transferability of its visual representations.
Further analyses support the role of statement verification in distinguishing clinically meaningful textual differences.

\noindent Our contributions are summarized as follows:
\begin{itemize}
  \item We propose \textbf{\method}, a novel vision-language framework for brain MRI that transfers report-based statement verification to multi-sequence images, enabling zero-shot free-text inference.
  \item We introduce \textbf{MR-RATE-cFact}, a counterfactual zero-shot benchmark of finding and counterfactual statements from MR-RATE reports.
  \item We demonstrate improved counterfactual discrimination and strong zero-shot performance, with transferable visual representations for extensive downstream tasks.
\end{itemize}

\section{Related Work}
\label{sec:related}
\subsection{Vision-Language Models for Medical Imaging}
Contrastive pretraining on paired radiology reports started with chest X-rays~\cite{convirt2022,chexzero2022,biovil2022} and was extended to 3D CT~\cite{ctrate2026,merlin2026}, while BiomedCLIP~\cite{biomedclip2023} and ConceptCLIP~\cite{conceptclip2026} were pretrained on figure-caption pairs from biomedical literature.
Later work aligned text with image regions~\cite{gloria2021,mgca2022,radzero2025,glint2026} and anatomical structures~\cite{fvlm2025}, or added supervision from extracted labels and entities~\cite{medclip2022,medklip2023}.
Generative VLMs, such as RadFM~\cite{radfm2025} for radiology and MedGemma~\cite{medgemma2026natmed,medgemma2026} for general medicine, coupled a vision encoder with a large language model (LLM) to cover diverse tasks.

For brain MRI, Prima~\cite{prima2026} contrasted each study with a summary of its report, written by an LLM as a list of abnormal findings, and HLIP~\cite{hlip2026} introduced an efficient hierarchical attention for studies that comprise multiple sequences.
ItemizedCLIP~\cite{itemizedclip2026} matched each itemized finding of a report to its own visual evidence, and brat~\cite{brat2026} aligned report sentences with multiple query-based embeddings extracted from MRI volumes.
These brain MRI VLMs relied on contrastive supervision and remained insensitive to the details of a report, such as the laterality, location, signal, size or existence of a finding, which \method addresses through statement-level report supervision.

\subsection{Self-Supervised Learning for Medical Imaging}
Self-supervised learning on 3D medical images alone yields fine-grained representations that transfer well to downstream tasks~\cite{modelsgenesis2021,voco2024,3dino2025,brainmvp2025}.
Recent foundation models were pretrained at scale: BrainIAC~\cite{brainiac2026} with contrastive learning, Triad~\cite{triad2026} with masked image modeling and text-guided distribution alignment, and NeuroVFM~\cite{neurovfm2026} and Neuro-JEPA~\cite{neurojepa2026} with the joint-embedding prediction of V-JEPA~2~\cite{vjepa22025}.
\method also builds on V-JEPA~2 but, unlike these models, jointly encodes the multiple sequences of a study as channels of a unified input.

\begin{figure*}[t]
  \centering
  \includegraphics[width=\textwidth]{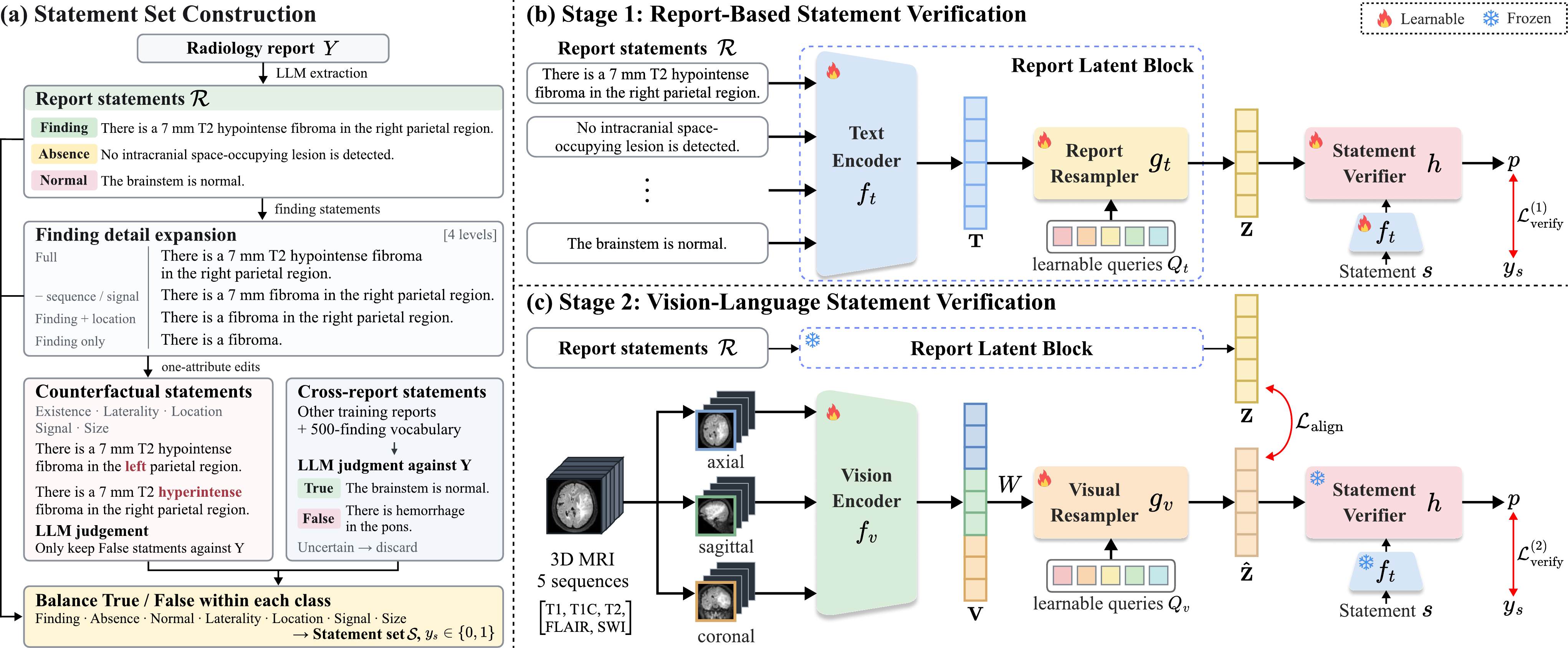}
    \caption{The overall framework of \method. (a) Statement set construction: an LLM extracts report statements and writes their counterfactuals, and statements from other reports are added. (b) Stage 1, report-based statement verification, learns to verify statements against radiology reports, encoding findings and their clinical attributes into a latent representation. (c) Stage 2, vision-language statement verification, trains a multi-sequence MRI encoder to predict this representation and evaluate statements using the frozen statement verifier.}
  \label{fig:method}
\end{figure*}

\subsection{Textual Counterfactuals for VLMs}
VLMs often failed to separate captions that differed in an attribute, a relation, word order or negation~\cite{winoground2022,aro2023,sugarcrepe2023,negbench2025}, motivating training with minimally edited or negated textual counterfactuals~\cite{aro2023,tripletclip2024,negbench2025}.
Medical applications used such counterfactuals for training~\cite{cxralign2025,nast2026,colipri2026} or judged them true or false given the image~\cite{mahmood2023fact,mahmood2025phrase}, mostly in chest imaging and with an emphasis on negation.
\method makes statement verification the pretraining objective for brain MRI, with counterfactuals covering diverse attributes beyond negation.

\section{Method}
\label{sec:method}

\subsection{Problem Formulation}
\label{sec:problem}
Let $X$ denote a multi-sequence brain MRI study and $Y$ its corresponding radiology report.
An LLM extracts $n$ \textbf{report statements} from $Y$, forming $\mathcal{R}=\{r_1,\ldots,r_n\}$.
These statements and their textual counterfactuals provide the basis for constructing a verifiable \textbf{statement set} $\mathcal{S}$ for each study.
Each statement $s\in\mathcal{S}$ is labeled $y_s\in\{0,1\}$, indicating whether it is true (1) or false (0) for $Y$.
The goal is to preserve clinically meaningful distinctions between statements across report and MRI representations.
\method predicts $p(y_s\mid X,s)$, the probability assigned to label $y_s$ for statement $s$ given the MRI study $X$.
\Cref{fig:method} illustrates the overall framework.

\subsection{Statement Set Construction}
\label{sec:statements}
\paragraph{Report statements}
There are three types of report statements: \emph{finding} statements that assert a radiologic finding,
\emph{absence} statements that deny one, and
\emph{normal} statements about normal anatomy.
Brain MRI findings are often complex statements with extensive detail of findings.
The LLM therefore rewrites each finding statement at four levels of detail:
the full sentence; the sentence without sequence and signal descriptors; the finding with its location; and the finding alone.

\paragraph{Counterfactual statements}
From each finding statement of the report, the LLM writes one-attribute edits of five types: \emph{existence}, \emph{laterality}, \emph{location}, \emph{signal}, and \emph{size} when the statement specifies that attribute. An edit is kept only when the LLM judges it false against the full report.

\paragraph{Finding vocabulary and cross-report sampling}
Statements from other reports are chosen to cover a wide range of findings while keeping common findings common. We define a \emph{finding vocabulary} by letting the LLM mine the named findings in all reports and merge synonyms into canonical names, and keep the 500 most frequent names. For each report we draw six types of cross-report statements from training reports: a finding placed in a structure this report calls normal; a finding that this report negates; a finding with the same name and location; a normal or absence statement; a statement with a finding chosen from the vocabulary; and such a statement written as a negation. Vocabulary findings are drawn with probability proportional to the square root of their frequency. An LLM labels drawn cross-report statements as true, false, or uncertain against the report; uncertain statements are dropped.

\paragraph{Balanced training statement set}
Statements are grouped into seven classes: the \emph{finding}, \emph{absence} and \emph{normal} classes, and the \emph{laterality}, \emph{location}, \emph{signal} and \emph{size} counterfactual classes; \emph{existence} counterfactuals fall into the absence or normal class. We balance true and false statements by class to prevent the model from learning truthfulness shortcuts from the statement wording. Full details of statement set construction are available in the Supplementary material.

\subsection{Stage 1: Report-Based Statement Verification}
\label{sec:stage1}
\paragraph{Report latent block}
The report latent block produces a report latent representation $\mathbf{Z}$ from the report statements $\mathcal{R}$ using the text encoder $f_t$ and report resampler $g_t$.
The text encoder $f_t$~\cite{mpnet2019} maps each report statement $r_i$ to an embedding $\mathbf{t}_i=\operatorname{MeanPool}(f_t(r_i))\in\mathbb{R}^{d}$.
The report statements are represented as $\mathbf{T}=[\mathbf{t}_1,\ldots,\mathbf{t}_n]^\top\in\mathbb{R}^{n\times d}$, where $d$ is the embedding dimension.
The report resampler $g_t$ aggregates $\mathbf{T}$ using $m$ learnable queries $\mathbf{Q}_t$~\cite{blip22023} as the initial query representations.
It consists of two Transformer decoder blocks~\cite{transformer2017,detr2020}, collectively denoted by $D$.
Each block applies non-causal multi-head self-attention to the query representations, followed by multi-head cross-attention to the key/value features and a feed-forward network.
With $\mathbf{T}$ as the key/value features, the resampler produces $\mathbf{Z}=g_t(\mathbf{Q}_t,\mathbf{T})\in\mathbb{R}^{m\times d}$.
The visual resampler $g_v$ and statement verifier $h$, described below, use the same decoder architecture with separate parameters.

\paragraph{Report-based statement verification}
The report latent representation $\mathbf{Z}$ provides the context for verifying each statement $s$.
The shared text encoder $f_t$ encodes $s$ into token embeddings $\mathbf{H}_s=f_t(s)\in\mathbb{R}^{\ell\times d}$, where $\ell$ is the number of text tokens in $s$.
The statement verifier $h$ employs the decoder architecture $D$, with $\mathbf{H}_s$ as the initial query representations and $\mathbf{Z}$ as keys and values.
The decoder output is mean-pooled and passed to an MLP head to produce a scalar logit, which a sigmoid converts into the probability $p_s^{(1)}$ that $s$ is true according to the report:
\begin{equation}
  p_s^{(1)} = \sigma\!\left(\operatorname{MLP}\!\left(\operatorname{MeanPool}\!\left(h(\mathbf{H}_s,\mathbf{Z})\right)\right)\right).
  \label{eq:verification}
\end{equation}
where $\sigma$ denotes the sigmoid function.

For loss aggregation, we use seven classes: the three statement and four attribute classes (laterality, location, signal, and size).
Training in Stage 1 minimizes binary cross-entropy, averaged within each loss group and then equally across the groups present in the minibatch:
\begin{equation}
  \begin{aligned}
    \mathcal{L}_{\mathrm{verify}}^{(1)}
    ={}& -\frac{1}{|\mathcal{G}|}
    \sum_{g\in\mathcal{G}}\frac{1}{|\mathcal{B}_g|}
    \sum_{s\in\mathcal{B}_g}\\
    &\quad\big[
      y_s\log p_s^{(1)}
      +(1-y_s)\log(1-p_s^{(1)})
    \big],
  \end{aligned}
  \label{eq:verify}
\end{equation}
where $\mathcal{G}$ is the set of loss groups $g$ present in the minibatch and $\mathcal{B}_g$ contains the statement instances assigned to $g$.
The Stage 1 objective is
\begin{equation}
  \mathcal{L}_{\mathrm{stage1}}
  =
  \mathcal{L}_{\mathrm{verify}}^{(1)}.
  \label{eq:stage1_loss}
\end{equation}
After pretraining, $f_t$, $g_t$, and $h$ are frozen in Stage 2.

\subsection{Stage 2: Vision-Language Statement Verification}
\label{sec:stage2}
\paragraph{MRI input preparation}
Brain MRI sequences provide complementary information about a finding, and its visibility can vary across orientations.
Here, we select T1-weighted, T2-weighted (T2), fluid-attenuated inversion recovery (FLAIR), and susceptibility-weighted imaging (SWI) sequences.
T1-weighted scans are further separated into non-contrast (T1) and contrast-enhanced (T1C) inputs.
Each study is represented in three views (axial, sagittal, and coronal), with five channels per view arranged in the fixed order \emph{T1}, \emph{T1C}, \emph{T2}, \emph{FLAIR}, and \emph{SWI}.
Acquisitions matching the target orientations are used when available, with missing views extracted from a selected source volume of the same sequence.
The selected volumes are registered to a common MNI atlas space~\cite{icbm2009,icbm2011} and missing sequences are represented by zero-filled channels.

\paragraph{Visual encoding and latent prediction}
The shared vision encoder $f_v$ is initialized from V-JEPA~2~\cite{vjepa22025}, with its pretrained RGB patch-embedding weights replicated across five input channels, one per MRI sequence, and scaled by $3/5$.
It processes each of the three views independently, and the resulting visual token sequences are concatenated into $\mathbf{V}\in\mathbb{R}^{3n_v\times d_v}$  along the token dimension:
\begin{equation}
  \mathbf{V}
  =
  \operatorname{Concat}\!\left(
    f_v(X_{\mathrm{axi}}),
    f_v(X_{\mathrm{sag}}),
    f_v(X_{\mathrm{cor}})
  \right),
  \label{eq:visual_tokens}
\end{equation}
where $n_v$ is the number of tokens per view and $d_v$ is the visual feature dimension.

A linear projection layer $W$ maps $\mathbf{V}$ from feature dimension $d_v$ to the report embedding dimension $d$.
The projected visual tokens are then passed to the visual resampler $g_v$, which uses $m$ queries $\mathbf{Q}_v$ to predict the corresponding report latent representation $\hat{\mathbf{Z}}$:
\begin{equation}
  \tilde{\mathbf{V}} = W(\mathbf{V}),
  \qquad
  \hat{\mathbf{Z}}
  =
  g_v(\mathbf{Q}_v,\tilde{\mathbf{V}})
  \in\mathbb{R}^{m\times d}.
  \label{eq:latent_prediction}
\end{equation}
$g_v$ follows the decoder $D$ with separately initialized Transformer blocks, followed by layer normalization.
Its trainable queries $\mathbf{Q}_v$ are initialized from the Stage 1 report queries $\mathbf{Q}_t$.

\paragraph{Training objectives}
Stage 2 jointly optimizes vision-language alignment and statement verification.
The alignment loss measures the mean cosine distance between corresponding latent tokens in the predicted representation $\hat{\mathbf{Z}}$ and the report latent representation $\mathbf{Z}$:
\begin{equation}
  \mathcal{L}_{\mathrm{align}}(\hat{\mathbf{Z}},\mathbf{Z})
  =
  \frac{1}{m}\sum_{j=1}^{m}
  \left(
    1-
    \frac{\hat{\mathbf{z}}_j^\top\mathbf{z}_j}
    {\|\hat{\mathbf{z}}_j\|_2\|\mathbf{z}_j\|_2}
  \right),
  \label{eq:alignment}
\end{equation}
where $\hat{\mathbf{z}}_j$ and $\mathbf{z}_j$ are the $j$-th latent token vectors of $\hat{\mathbf{Z}}$ and $\mathbf{Z}$, respectively.
This prediction in representation space is conceptually similar to VL-JEPA~\cite{vljepa2026}.

For statement verification, the frozen statement verifier $h$ predicts $p_s^{(2)}=\sigma(h(\mathbf{H}_s,\hat{\mathbf{Z}}))$, and $\mathcal{L}_{\mathrm{verify}}^{(2)}$ measures the group-averaged binary cross-entropy in Eq.~\ref{eq:verify}.
Gradients from this loss propagate through $h$ to update $f_v$, $W$, and $g_v$.
The overall Stage 2 objective is
\begin{equation}
  \mathcal{L}_{\mathrm{stage2}}
  =
  \mathcal{L}_{\mathrm{align}}
  +
  \mathcal{L}_{\mathrm{verify}}^{(2)}.
  \label{eq:loss}
\end{equation}

\paragraph{Zero-shot inference}
For a multi-sequence brain MRI study $X$ and any free-text statement $s$, the predicted report latent representation $\hat{\mathbf{Z}}$ (\cref{eq:latent_prediction}) and the statement token embeddings $\mathbf{H}_s = f_t(s)$ give the probability that $s$ is true as $p(y_s{=}1\mid X,s)=\sigma\big(h(\mathbf{H}_s,\hat{\mathbf{Z}})\big)$.

\subsection{Counterfactual Zero-shot Benchmark}
Common finding-classification zero-shot benchmarks primarily access the presence of findings with prompt (``There is [finding].''). They do not test whether a model correctly reads the details that radiology reports state, even though a one-word edit of a side, site, signal or size significantly changes the meaning of a finding. Therefore, we introduce the zero-shot counterfactual benchmark (\textbf{cFact}), in which each finding statement $s$ and its LLM-generated counterfactuals $s'$ (\cref{sec:statements}) are evaluated. cFact can be measured for any model with a score $\phi(X,s)$ used for zero-shot given an image $X$ and free-text statement $s$. For cFact on MR-RATE (\textbf{MR-RATE-cFact}), we use finding statements of $\mathcal{R}$ from the test split as $\mathcal{S}$, and generate counterfactual types $a\in\{$existence, laterality, location, signal, size$\}$. Let $\mathcal{S}'_a$ be the set of counterfactual statements of type $a$ and $\mathcal{S}_a$ be the set of finding statements used to generate $\mathcal{S}'_a$. cFact reports two scores for each $a$: (1) the pooled area under the ROC curve (AUROC) defined as $\mathrm{AUROC}_a=\Pr\big(\phi(X_s,s)>\phi(X_{s'},s')\big)$ over $s\in\mathcal{S}_a$ and $s'\in\mathcal{S}'_a$, and (2) the accuracy on $\mathcal{S}_a\cup\mathcal{S}'_a$ at a single per-model threshold $\tau^\star$, chosen to maximize the balanced accuracy between $\mathcal{S}=\bigcup_a\mathcal{S}_a$ and $\mathcal{S'}=\bigcup_a\mathcal{S}'_a$ (Youden's $J$ statistic); we also report the accuracy on $\mathcal{S}$, the share of all finding statements accepted at $\tau^\star$.
\section{Experiments}
\label{sec:experiments}

\subsection{Datasets}
\label{sec:datasets}

\paragraph{Training dataset}
MR-RATE~\cite{mrrate2026} is a public dataset pairing multi-sequence MRI studies with radiology reports.
We follow the official patient-level split, with 88,568 training, 3,764 validation, and 5,550 test studies retained after preprocessing.
The officially released labels for 37 findings are used for zero-shot and downstream classification.

\paragraph{Evaluation datasets}
For external dataset evaluations, we follow the training settings and data splits from Neuro-JEPA~\cite{neurojepa2026}.
BIND-MGH~\cite{bind2025} is used for zero-shot classification of 15 findings on its test split of 4,257 clinical brain MRI sessions.
The Alzheimer's Disease Neuroimaging Initiative (ADNI)~\cite{adni2010} provides longitudinal MRI for Alzheimer's disease (AD) versus cognitively normal (CN) classification, with 244 test scans from the ADNI1 subset.
UCSF-PDGM~\cite{ucsfpdgm2022} contains preoperative glioma MRI for isocitrate dehydrogenase (IDH) mutation prediction and overall survival prediction, with 246 training, 124 validation, and 125 test patients. Input sequences comprise T1 and T2 for ADNI and the available T1, T1C, T2, FLAIR, and SWI sequences for BIND-MGH and UCSF-PDGM.

\subsection{Evaluation Metrics}
\label{sec:metrics}
For multi-label tasks, we report macro-averaged metrics. For classification tasks, we measure AUROC. Overall survival prediction is evaluated with the concordance index (C-index). Report generation is assessed for lexical agreement and clinical fidelity. Natural language generation (NLG) metrics include BLEU-1, BLEU-4~\cite{bleu2002}, and METEOR~\cite{meteor2005}, and clinical fidelity is measured with macro precision, recall, F1, and CRG score~\cite{crg2025} from the official MR-RATE pathology labeler~\cite{mrrate2026}. We further introduce \emph{statement metrics}, for which an LLM judge evaluates the generated report against the ground-truth report, giving (1) the F1 of findings, which, like the MR-RATE labeler, measures only whether findings are present but over an open vocabulary, the recall of findings stated with the correct (2) location or with (3) all details, and (4) the \emph{counterfactual rate}, defined as the share of ground-truth findings for which the generated report states a counterfactual. Exact details are available in supplementary material.

\begin{figure*}[t]
  \centering
  \includegraphics[width=\textwidth]{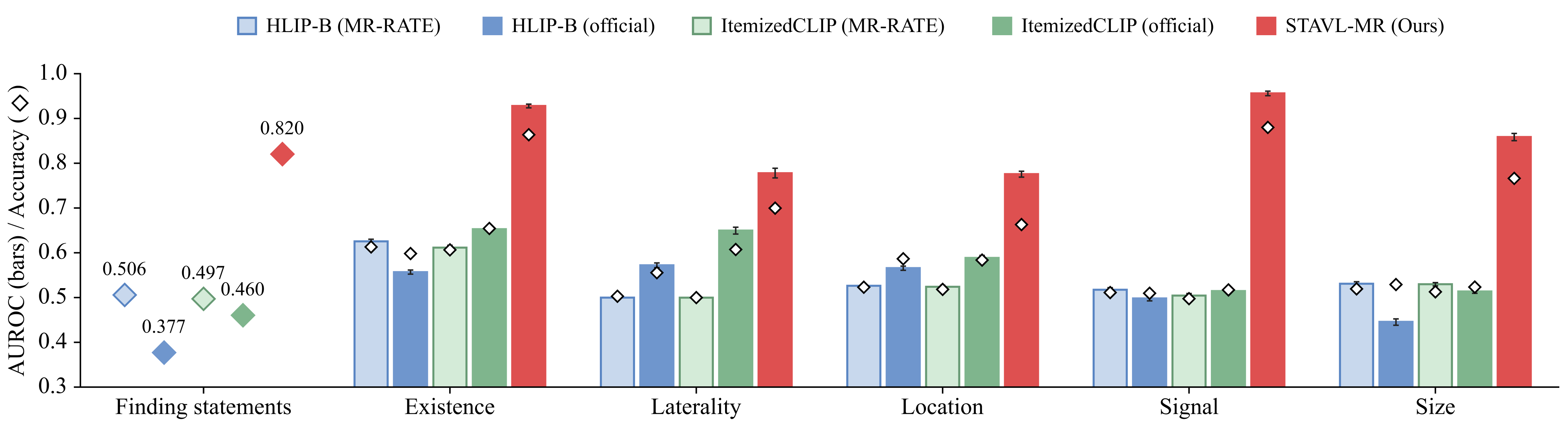}
  \caption{Counterfactual zero-shot benchmark on the MR-RATE test set (MR-RATE-cFact).
Pooled AUROC (bars, with 95\% bootstrap confidence intervals over studies) and threshold-based accuracy (diamonds) for distinguishing finding statements from each type of counterfactual.
The threshold is set per model to maximize the balanced accuracy between all finding statements and all counterfactuals; the leftmost column shows the share of finding statements accepted at this threshold.}
  \label{fig:zero_shot_h}
\end{figure*}

\subsection{Implementation Details}
\label{sec:implementation}

The text encoder $f_t$ is initialized from MPNet (``all-mpnet-base-v2'')~\cite{mpnet2019}, and the vision encoder $f_v$ from V-JEPA~2 ViT-L~\cite{vjepa22025}.
We set $d_v=1024$, $d=768$ and $m=32$, and $g_t$, $g_v$ and $h$ each contain two Transformer blocks.
All volumes are aligned to the ICBM 2009c template~\cite{icbm2009,icbm2011} and cropped or padded to $264\times256\times256$ voxels per view.
Pretraining uses 8 NVIDIA H200 GPUs for Stage 1 and 16 for Stage 2.
We use Qwen3.8-27B~\cite{qwen382026} for statement construction and statement metrics.
For report generation, the encoder tokens are passed through an MLP connector to Qwen3-4B-Instruct~\cite{yang2025qwen3technicalreport} fine-tuned with LoRA~\cite{hu2022lora}.
Further details are provided in the supplementary material.

\begin{table}[t]
  \caption{Zero-shot classification results. The best and second-best results are shown in bold and underlined, respectively.}
  \label{tab:all_zeroshot}
  \centering
  \footnotesize
  \setlength{\tabcolsep}{0pt}
  \begin{tabularx}{\linewidth}{@{}l<{\hspace{0.4em}}*{4}{Y}@{}}
    \toprule
    & {\fontsize{7.5}{9}\selectfont MR-RATE} & {\fontsize{7.5}{9}\selectfont BIND-MGH} & \multicolumn{2}{@{}c@{}}{\fontsize{7.5}{9}\selectfont ADNI} \\
    \cmidrule(l{0.4em}r{0.4em}){2-2} \cmidrule(l{0.4em}r{0.4em}){3-3} \cmidrule(l{0.4em}r{0.4em}){4-5}
    Method & {\scriptsize 37 findings} & {\scriptsize 15 findings} & {\scriptsize Cerebral atr.} & {\scriptsize Alzheimer's} \\
    \midrule[\heavyrulewidth]
    \multicolumn{5}{@{}c@{}}{Official pretrained weights} \\
    \midrule
    \multicolumn{5}{@{}l}{\textit{Generative VLMs}} \\
    RadFM~\cite{radfm2025}                 & 0.482 & 0.494 & 0.493 & 0.391 \\
    MedGemma~1.5~\cite{medgemma2026}       & 0.637 & 0.582 & 0.626 & 0.522 \\
    \addlinespace[2pt]
    \multicolumn{5}{@{}l}{\textit{2D contrastive VLMs}} \\
    BiomedCLIP~\cite{biomedclip2023}       & 0.525 & 0.568 & 0.533 & 0.465 \\
    ConceptCLIP~\cite{conceptclip2026}     & 0.502 & 0.549 & 0.651 & \underline{0.648} \\
    \addlinespace[2pt]
    \multicolumn{5}{@{}l}{\textit{3D contrastive VLMs}} \\
    brat~\cite{brat2026}                   & 0.398 & 0.485 & 0.404 & 0.400 \\
    Prima~\cite{prima2026}                 & 0.563 & 0.594 & 0.552 & 0.474 \\
    HLIP~\cite{hlip2026}                   & 0.769 & 0.671 & \underline{0.686} & 0.578 \\
    ItemizedCLIP~\cite{itemizedclip2026}   & \underline{0.785} & \textbf{0.711} & 0.672 & 0.639 \\
    \midrule
    \multicolumn{5}{@{}c@{}}{Trained on MR-RATE} \\
    \midrule
    Prima~\cite{prima2026}                 & 0.464 & 0.495 & 0.483 & 0.536 \\
    HLIP~\cite{hlip2026}                   & 0.747 & 0.604 & 0.551 & 0.545 \\
    ItemizedCLIP~\cite{itemizedclip2026}   & 0.766 & 0.603 & 0.639 & 0.600 \\
    \oursmidrule
    \rowcolor{oursgray}[0pt][0pt]
    \ourstop\oursbot\textbf{\method~(Ours)}        & \textbf{0.835} & \underline{0.691} & \textbf{0.741} & \textbf{0.689} \\
    \oursbottomrule
  \end{tabularx}
\end{table}

\subsection{Baselines}
\label{sec:baselines}
For zero-shot evaluation, the baselines comprise generative VLMs (RadFM~\cite{radfm2025} and MedGemma~1.5~\cite{medgemma2026}), models pretrained on 2D image-caption pairs (BiomedCLIP~\cite{biomedclip2023} and ConceptCLIP~\cite{conceptclip2026}), and models pretrained on 3D image-report pairs (brat~\cite{brat2026}, Prima~\cite{prima2026}, HLIP~\cite{hlip2026}, and ItemizedCLIP~\cite{itemizedclip2026}).
In addition, downstream tasks include self-supervised models pretrained on 3D MRI (BrainIAC~\cite{brainiac2026}, Triad~\cite{triad2026}, Neuro-JEPA~\cite{neurojepa2026}, and NeuroVFM~\cite{neurovfm2026}).
All baselines are evaluated with their official pretrained weights, and brat-Multimodal is selected to support multi-sequence inputs.

Prima, HLIP, and ItemizedCLIP were pretrained on UM-220K~\cite{prima2026} with approximately 220,000 brain MRI studies and over 5.6 million volumes, whereas our preprocessed MR-RATE cohort contains 97,882 studies and 705,254 volumes.
We therefore train and evaluate Prima, HLIP, and ItemizedCLIP using MR-RATE, enabling direct comparison.
Retraining follows the official implementations and adheres as closely as possible to the official settings.

\section{Results}

\label{sec:results}

\subsection{Zero-shot Evaluation}
\label{sec:zeroshot}
For zero-shot classification of findings, we use the question prompt ``Is there [finding]?'' for generative VLMs, and use the positive prompt ``There is [finding].'' for all other VLMs. For 37 MR-RATE and 15 BIND-MGH labels, the labels were used as findings. For ADNI AD/CN classification, we used ``cerebral atrophy'' and ``Alzheimer's disease''.

\Cref{tab:all_zeroshot} shows that \method achieves the highest AUROC on MR-RATE and ADNI tasks and the second-highest score on BIND-MGH.
These results suggest that statement verification provides useful supervision for associating MRI findings with their clinical descriptions.

\begin{table}[t]
  \caption{Downstream performance on classification and survival prediction tasks. $^\ast$: Results from~\cite{neurojepa2026}.}
  \label{tab:all_downstream}
  \centering
  \footnotesize
  \setlength{\tabcolsep}{0pt}
  \begin{tabularx}{\linewidth}{@{}l<{\hspace{0.4em}}*{4}{Y}@{}}
      \toprule
      & MR-RATE
      & ADNI
      & \multicolumn{2}{@{}c@{}}{UCSF-PDGM} \\
    
      \cmidrule(l{0.4em}r{0.4em}){2-2}
      \cmidrule(l{0.4em}r{0.4em}){3-3}
      \cmidrule(l{0.4em}r{0.4em}){4-5}
    
      Method
      & {\scriptsize 37 findings}
      & {\scriptsize AD vs.\ CN}
      & IDH
      & Survival \\
    
      \midrule[\heavyrulewidth]
    \multicolumn{5}{@{}c@{}}{Official pretrained weights} \\
    \midrule
    \multicolumn{5}{@{}l}{\textit{3D SSL models}} \\
    BrainIAC~\cite{brainiac2026}           & 0.752 & 0.874 & 0.834\sig & 0.662\sig \\
    Triad~\cite{triad2026}                 & 0.765 & 0.814 & 0.786 & 0.603 \\
    Neuro-JEPA-B~\cite{neurojepa2026}      & 0.838 & \underline{0.883}\sig & 0.955\sig & 0.715\sig \\
    Neuro-JEPA-L~\cite{neurojepa2026}      & 0.839 & \textbf{0.904} & \underline{0.963}\sig & 0.720\sig \\
    NeuroVFM~\cite{neurovfm2026}           & 0.839 & 0.738 & 0.857\sig & 0.711\sig \\
    \addlinespace[2pt]
    \multicolumn{5}{@{}l}{\textit{3D contrastive VLMs}} \\
    brat~\cite{brat2026}                   & 0.763 & 0.707 & 0.852 & 0.688 \\
    Prima~\cite{prima2026}                 & 0.814 & 0.672 & 0.874 & 0.706 \\
    HLIP~\cite{hlip2026}                   & \underline{0.884} & 0.821 & 0.890 & \underline{0.725} \\
    ItemizedCLIP~\cite{itemizedclip2026}   & 0.864 & 0.709 & 0.877 & 0.655 \\
    \midrule
    \multicolumn{5}{@{}c@{}}{Trained on MR-RATE} \\
    \midrule
    Prima~\cite{prima2026}                 & 0.804 & 0.525 & 0.729 & 0.582 \\
    HLIP~\cite{hlip2026}                   & 0.845 & 0.639 & 0.800 & 0.599 \\
    ItemizedCLIP~\cite{itemizedclip2026}   & 0.833 & 0.645 & 0.798 & 0.662 \\
    \oursmidrule
    \rowcolor{oursgray}[0pt][0pt]
    \ourstop\oursbot\textbf{\method~(Ours)}        & \textbf{0.890} & 0.879 & \textbf{0.967} & \textbf{0.768} \\
    \oursbottomrule
  \end{tabularx}
\end{table}

\begin{table*}[t]
  \caption{Quantitative results for downstream report generation on MR-RATE.}
  \label{tab:mrrate_rrg}
  \centering
  \footnotesize
  \setlength{\tabcolsep}{0pt}

  \begin{tabularx}{\linewidth}{@{}l<{\hspace{4pt}}*{11}{Y}@{}}
    \toprule
    & \multicolumn{4}{>{\hspace{4pt}}c<{\hspace{0.7em}}}{MR-RATE labeler} & \multicolumn{3}{>{\hspace{0.7em}}c<{\hspace{0.7em}}}{NLG metrics} & \multicolumn{4}{>{\hspace{0.7em}}c}{Statement metrics (\cref{sec:metrics})} \\
    \cmidrule(l{4pt}r{0.7em}){2-5} \cmidrule(l{0.7em}r{0.7em}){6-8} \cmidrule(l{0.7em}){9-12}
    Method & CRG & F1 & Precision & Recall & BLEU-1 & BLEU-4 & METEOR & F1  
    & {\scriptsize Location\,$\uparrow$}
    & {\scriptsize Full details\,$\uparrow$}
    & {\scriptsize Counterfact.\,$\downarrow$} \\
    \midrule[\heavyrulewidth]
    \multicolumn{12}{@{}c@{}}{Official pretrained weights} \\
    \midrule
    \multicolumn{12}{@{}l}{\textit{3D SSL models}} \\
    BrainIAC~\cite{brainiac2026} & 0.365 & 0.053 & 0.148 & 0.044 & 0.318 & 0.169 & 0.180 & 0.104 & 0.047 & 0.042 & 0.433 \\
    Triad~\cite{triad2026} & 0.378 & 0.061 & 0.146 & 0.044 & 0.428 & 0.281 & 0.248 & 0.142 & 0.068 & 0.061 & 0.429 \\
    Neuro-JEPA-B~\cite{neurojepa2026} & 0.406 & 0.137 & 0.219 & 0.114 & 0.438 & 0.276 & 0.243 & 0.214 & 0.109 & 0.093 & 0.319 \\
    Neuro-JEPA-L~\cite{neurojepa2026} & 0.405 & 0.145 & 0.273 & 0.119 & 0.439 & 0.279 & 0.245 & 0.217 & 0.109 & 0.095 & 0.320 \\
    NeuroVFM~\cite{neurovfm2026} & 0.419 & 0.154 & 0.257 & 0.123 & 0.455 & 0.294 & 0.254 & 0.252 & 0.129 & 0.115 & 0.326 \\
    \addlinespace[2pt]
    \multicolumn{12}{@{}l}{\textit{3D contrastive VLMs}} \\
    brat~\cite{brat2026} & 0.361 & 0.036 & 0.086 & 0.025 & 0.425 & 0.278 & 0.245 & 0.091 & 0.043 & 0.039 & 0.497 \\
    Prima~\cite{prima2026} & 0.407 & 0.093 & 0.173 & 0.077 & 0.465 & \underline{0.303} & 0.259 & 0.206 & 0.108 & 0.097 & 0.352 \\
    HLIP~\cite{hlip2026} & \underline{0.444} & \underline{0.188} & 0.280 & \underline{0.154} & \underline{0.480} & \textbf{0.308} & \textbf{0.263} & \underline{0.304} & \underline{0.161} & \underline{0.140} & \underline{0.286} \\
    ItemizedCLIP~\cite{itemizedclip2026} & 0.422 & 0.178 & \textbf{0.313} & 0.139 & 0.458 & 0.293 & 0.254 & 0.276 & 0.142 & 0.124 & 0.313 \\
    \midrule
    \multicolumn{12}{@{}c@{}}{Trained on MR-RATE} \\
    \midrule
    Prima~\cite{prima2026} & 0.400 & 0.075 & 0.137 & 0.063 & 0.454 & 0.297 & 0.255 & 0.177 & 0.087 & 0.079 & 0.366 \\
    HLIP~\cite{hlip2026} & 0.415 & 0.114 & 0.199 & 0.093 & 0.472 & \underline{0.303} & 0.256 & 0.229 & 0.129 & 0.116 & 0.324 \\
    ItemizedCLIP~\cite{itemizedclip2026} & 0.419 & 0.126 & 0.207 & 0.103 & 0.455 & 0.294 & 0.253 & 0.241 & 0.127 & 0.114 & 0.334 \\
    \oursmidrule
    \rowcolor{oursgray}[0pt][0pt]
    \ourstop\oursbot\textbf{\method~(Ours)} & \textbf{0.470} & \textbf{0.223} & \underline{0.297} & \textbf{0.190} & \textbf{0.483} & \underline{0.303} & \underline{0.260} & \textbf{0.335} & \textbf{0.193} & \textbf{0.169} & \textbf{0.252} \\
    \oursbottomrule
  \end{tabularx}
\end{table*}

\subsection{MR-RATE-cFact}
\label{sec:counterfactual_zs_results}
\Cref{fig:zero_shot_h} reports the counterfactual zero-shot benchmark on the MR-RATE test set (MR-RATE-cFact). For $\phi(X,s)$, we use $p(y_s{=}1\mid X,s)$ for \method and the image-text cosine similarity for contrastive VLMs. 
\method distinguishes report statements from every counterfactual type, achieving markedly higher AUROC across all types compared to baseline models.
With a single decision threshold per model, \method accepts 82.0\% of the true finding statements while rejecting most counterfactual statements, whereas the baselines struggle to separate the two sets.
These results indicate that contrastive pretraining fails to capture the details of the findings, which statement verification pretraining learns explicitly.

\subsection{Downstream Evaluation}

\label{sec:downstream}
\paragraph{Classification across datasets}
Downstream classification results are summarized in \cref{tab:all_downstream}.
For MR-RATE labels, a linear probe is trained on pooled visual features from the frozen encoder.
\method achieves the highest macro-AUROC, supporting the effectiveness of the pretrained vision encoder in capturing visual information for individual findings.
For ADNI and UCSF-PDGM tasks, we follow the setup from Neuro-JEPA~\cite{neurojepa2026} and train ADNI classification with the NACC~\cite{Beekly2004} dataset and fine-tune the vision encoder with an attentive-pooling head. \method achieves the highest IDH AUROC across all baselines, and trails only Neuro-JEPA-B/L for the ADNI task. 

\paragraph{Overall survival prediction}
\Cref{tab:all_downstream} also reports overall survival prediction on the external UCSF-PDGM dataset, where \method achieves the highest C-index. Together, the IDH and survival results on UCSF-PDGM suggest the potential clinical utility of \method visual representations.

\paragraph{Radiology report generation}
\Cref{tab:mrrate_rrg} shows report generation metrics on the MR-RATE test set.
\method achieves the highest CRG and label F1, alongside the best statement metrics and the lowest counterfactual rate.
The improvements are consistent for clinical and statement metrics.
All encoders use their native image tokens, except \method{} and the official HLIP, whose native grids are mean-pooled by $2{\times}2{\times}2$ to a median of about 4.2k tokens, fewer than the native tokens of ItemizedCLIP (8.2k).
Since all other settings are identical, the results indicate that the visual representations of \method encode more accurate information on findings and their detailed attributes, leading to fewer contradictions of the reference report.

\subsection{Analysis}
\label{sec:analysis}

\begin{figure*}[t]
  \centering
  \includegraphics[width=\textwidth]{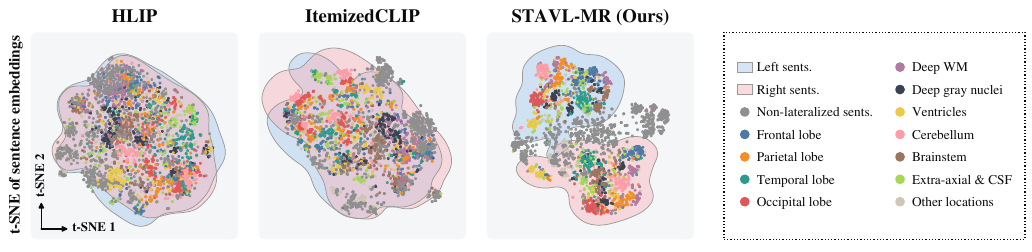}
  \caption{t-SNE of finding sentence embeddings. Points are finding sentences from the MR-RATE~\cite{mrrate2026} test set, colored by anatomical location; shaded regions enclose left- and right-sided sentences.}
  \label{fig:text_embedding_analysis}
\end{figure*}

\begin{table*}[t]
  \caption{Ablation study of \method.
  All variants use V-JEPA~2~\cite{vjepa22025} as the vision encoder.
  \cmark{} indicates an included component.}
  \label{tab:ablation}
  \centering
  \footnotesize
  \setlength{\tabcolsep}{2.5pt}
  \newcommand{\hdrshift}{-2.4pt}
  \edef\savedaboverulesep{\the\aboverulesep}\edef\savedbelowrulesep{\the\belowrulesep}
  \newcommand{\hdrpadbelow}{\rule[-\dimexpr\dp\strutbox+\savedaboverulesep\relax]{0pt}{\dimexpr\dp\strutbox+\savedaboverulesep\relax}}
  \newcommand{\hdrpadabove}{\rule{0pt}{\dimexpr\ht\strutbox+\savedbelowrulesep\relax}}
\setlength{\tabcolsep}{1pt}

\begin{tabularx}{\linewidth}{
  >{\hsize=1.2\hsize\linewidth=\hsize\centering\arraybackslash}X
  *{5}{>{\hsize=0.78\hsize\linewidth=\hsize\centering\arraybackslash}X}
  |
  *{6}{>{\hsize=1.15\hsize\linewidth=\hsize\centering\arraybackslash}X}
}
    \toprule
    \hdrpadbelow\multirow{2}{*}[\hdrshift]{Setting} &
    \multirow{2}{*}[\hdrshift]{\scriptsize\shortstack{Vision\\encoder}} & \multirow{2}{*}[\hdrshift]{\scriptsize\shortstack{Three-view\\concat.}}
    & \multirow{2}{*}[\hdrshift]{Stage 1} & \multicolumn{2}{c|}{Stage 2}
    & \multicolumn{2}{c}{Zero-shot} & {\scriptsize\mbox{Linear probing}} & \multicolumn{3}{c}{Report generation} \\
    \noalign{\global\aboverulesep=0pt\global\belowrulesep=0pt}
    \cmidrule(lr){5-6} \cmidrule(lr){7-8} \cmidrule(lr){9-9} \cmidrule(lr){10-12}
    \noalign{\global\aboverulesep=\savedaboverulesep\global\belowrulesep=\savedbelowrulesep}
    \hdrpadabove & & &
    & $\mathcal{L}_{\mathrm{verify}}$ & $\mathcal{L}_{\mathrm{align}}$
    & MR-RATE & BIND-MGH & MR-RATE & CRG & Statement F1 & Full details \\
    \midrule[\heavyrulewidth]
    (a) & \cmark &        &        &        &        & --    & -- & 0.818 & 0.376 & 0.138 & 0.060 \\
    (b) & \cmark & \cmark &        &        &        & --    & -- & 0.822 & 0.378 & 0.141 & 0.058 \\
    (c) & \cmark & \cmark & \cmark & \cmark &        & \underline{0.827} & \underline{0.690} & \underline{0.887} & 0.447 & 0.300 & 0.143 \\
    (d) & \cmark & \cmark & \cmark &        & \cmark & 0.803 & 0.683 & 0.881 & \underline{0.469} & \underline{0.333} & \underline{0.165} \\
    \rowcolor{oursgray}
    \ourstop\oursbot\textbf{\method}
    & \cmark & \cmark & \cmark & \cmark & \cmark
    & \textbf{0.835} & \textbf{0.691} & \textbf{0.890} & \textbf{0.470} & \textbf{0.335} & \textbf{0.169} \\
    \oursbottomrule
  \end{tabularx}
\end{table*}

\begin{figure}[t]
  \centering
  \includegraphics[width=\linewidth]{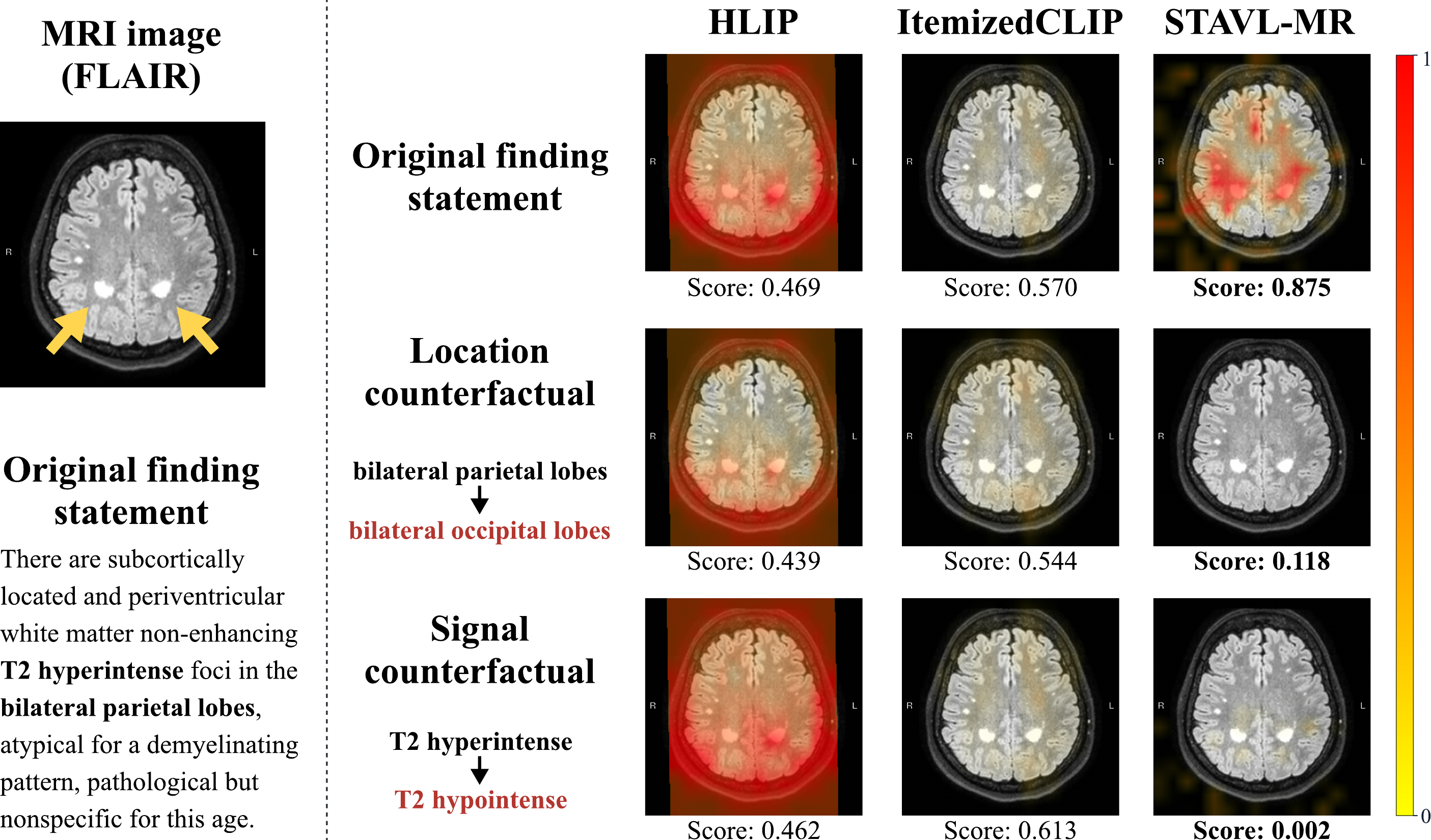}
  \caption{\textbf{Visualization of Grad-CAM maps.} Grad-CAM for an original finding statement and two of its counterfactuals on the same FLAIR slice. Each model's maps are scaled by the 99th percentile of the map for the original statement over the whole volume and clipped at 1. Overlay opacity is 0.7 times the scaled value. Scores are the predicted probability for \method{} and the image-text cosine similarity for HLIP and ItemizedCLIP.}
  \label{fig:visualization_analysis}
\end{figure}

\paragraph{Report embedding analysis}
For each model, we project the text embeddings of finding statements from the MR-RATE test set that each describe a single anatomical region on one side with t-SNE (\cref{fig:text_embedding_analysis}).
We sample up to 100 left-sided and 100 right-sided sentences from each of 10 representative anatomical locations and the remaining locations (\emph{other locations}), and 1{,}100 non-lateralized sentences.
Left and right-sided sentences largely overlap for HLIP and ItemizedCLIP, whereas \method separates them while keeping sentences of the same location grouped.

\paragraph{Visualization}
We visualize the regions that support a statement with token-level Grad-CAM~\cite{selvaraju2017gradcam} of each model's score (\cref{fig:visualization_analysis}). The map of \method{} for a statement of bilateral parietal T2 hyperintense foci lies at the correct locations. The map vanishes when the location or the signal is edited, meaning \method{} separates the statement from its counterfactuals in both its maps and scores. In contrast, HLIP and ItemizedCLIP give poorly localized maps for all three statements, and their cosine scores barely change. Full details are available in supplementary material.

\subsection{Ablation Study}
\label{sec:ablation}

\Cref{tab:ablation} presents an ablation study evaluating the effectiveness of the key components of \method.
All settings used V-JEPA~2~\cite{vjepa22025} with its RGB patch embedding expanded to five MRI sequence channels, and (a) served as the baseline without report supervision.
Three-view concatenation in (b) improved performance, consistent with the varying visibility of MRI findings across axial, sagittal, and coronal orientations.

Without $\mathcal{L}_{\mathrm{align}}$ (Eq.~\ref{eq:alignment}), setting (c) showed lower performance, particularly in report generation.
This suggests that aligning visual and report representations preserved the information needed to describe findings and their clinical attributes.
Omitting $\mathcal{L}_{\mathrm{verify}}$ (Eq.~\ref{eq:verify}) in setting (d) reduced classification performance, suggesting that explicit statement supervision improved clinical distinctions encoded in visual features beyond representation alignment alone.
The full model achieved the best performance across all evaluated tasks, supporting the complementary roles of multi-view input, report representation alignment, and statement supervision.

\section{Conclusion}
\label{sec:conclusion}
We present \method, a novel vision-language framework for brain MRI that learns to verify statements against radiology reports and transfers this ability to multi-sequence images.
Training on statement sets built from report statements, their single-attribute counterfactuals, and statements from other reports enables \method to capture clinical details, outperforming contrastive VLMs across all counterfactual types on our MR-RATE-cFact benchmark. \method also achieves strong zero-shot classification on MR-RATE and external datasets, and its visual representations transfer to downstream classification, survival prediction, and report generation with fewer contradictions.
These results suggest statement verification as an effective pretraining objective for clinically detailed visual representations.

\paragraph{Limitations and future work}
\method is trained only on brain MRI with five sequences and does not use other sequences such as diffusion-weighted imaging.
Statement sets and MR-RATE-cFact are built with an LLM from a single dataset and may contain labeling errors.
Future work will apply statement verification pretraining to other imaging modalities, such as CT and chest X-ray.


\section*{LLM Usage Statement}
Large language models were used for manuscript preparation, code assistance, report processing, and evaluation as described below.

\noindent \textbf{Writing.}
GPT-6 Astra (OpenAI) and Claude Fable 5.2 (Anthropic) were used to refine the grammar, wording, and organization of author-written text.
The authors reviewed and revised the suggestions and verified the scientific claims and references.

\noindent \textbf{Figures and code.}
The same tools were used to assist with plotting scripts and portions of the training and evaluation code.
The authors reviewed the assisted code and executed the experiments.

\noindent \textbf{Report processing.}
Qwen3.8-27B was used to extract and rewrite report statements, generate single-attribute counterfactuals, construct a canonical finding vocabulary, and assign truth labels to candidate statements based on the corresponding reports.
These procedures are described in the method section.

\noindent \textbf{Report generation.}
Qwen3-4B-Instruct was used as the report generation decoder, connected to the visual encoder through an MLP connector and fine-tuned with LoRA.
Training details are provided in the implementation section and supplementary material.

\noindent \textbf{Report evaluation.}
Qwen3.8-27B was used as an LLM judge to assess finding agreement, preservation of clinical attributes, and counterfactual errors in generated reports.
The official MR-RATE pathology labeler (Qwen3.5-35B-A3B) was used to extract pathology labels from generated reports for label-based evaluation.
These procedures are described in the evaluation section.

The authors take responsibility for the final manuscript, implementation, and reported results.

{
    \small
    \bibliographystyle{ieeenat_fullname}
    \bibliography{main}
}

\clearpage
\setcounter{page}{1}
\maketitlesupplementary
\appendix

\section{Availability and Review}
\label{sec:suppl_reproducibility}
\subsection{Code, Model, and Data Availability}
\label{sec:suppl_availability}
We will publicly release the pretrained weights of \method and the training and evaluation code.
The release will also include the constructed statement sets and the MR-RATE-cFact benchmark.
The LLM prompts used in this study are provided in
\cref{sec:suppl_prompts}.

\subsection{Physician Review}
\label{sec:suppl_review}
The dataset preprocessing (\cref{sec:suppl_data}), statement set construction (\cref{sec:suppl_statements}), and benchmark construction (\cref{sec:suppl_cfact}) pipelines were built and reviewed by a physician, who additionally inspected randomly sampled outputs from each pipeline.

\section{Additional Results}
\label{sec:suppl_results}
\subsection{Per-Finding Results on MR-RATE}
\label{sec:suppl_mrrate_perfinding}
\Cref{tab:suppl_mrrate_perfinding} reports the AUROC of \method for each of the 37 MR-RATE~\cite{mrrate2026} findings under zero-shot classification and linear probing.
\begin{table*}[t]
  \caption{Per-finding AUROC of \method on the MR-RATE test set (5{,}550 studies).}
  \label{tab:suppl_mrrate_perfinding}
  \centering
  \footnotesize
  \setlength{\tabcolsep}{4pt}
  \renewcommand{\arraystretch}{1.12}
  \begin{tabularx}{\textwidth}{@{}>{\raggedright\arraybackslash}Xrr@{\hspace{16pt}}>{\raggedright\arraybackslash}Xrr@{}}
    \toprule
    Finding & Zero-shot & Linear probe & Finding & Zero-shot & Linear probe \\
    \midrule
    Arachnoid cyst & 0.833 & 0.868 & Herniation of nucleus pulposus & 0.630 & 0.811 \\
    Cave of septum pellucidum & 0.772 & 0.862 & Hyperostosis of skull & 0.746 & 0.849 \\
    Cavernous hemangioma & 0.771 & 0.846 & Intracranial aneurysm & 0.604 & 0.761 \\
    Cerebellar degeneration & 0.871 & 0.933 & Intracranial meningioma & 0.851 & 0.888 \\
    Cerebral atrophy & 0.947 & 0.953 & Lacunar infarct & 0.913 & 0.925 \\
    Cerebral edema & 0.972 & 0.975 & Lipoma of brain & 0.741 & 0.849 \\
    Cerebral hemorrhage & 0.937 & 0.947 & Mastoiditis & 0.883 & 0.914 \\
    Cerebral infarction & 0.920 & 0.928 & Mega cisterna magna & 0.937 & 0.939 \\
    Chiari malformation & 0.752 & 0.871 & Metastatic malignant neoplasm to brain & 0.965 & 0.978 \\
    Choroid plexus cyst & 0.609 & 0.801 & Pituitary adenoma & 0.757 & 0.845 \\
    Chronic mastoiditis & 0.856 & 0.899 & Rathke's pouch cyst & 0.646 & 0.741 \\
    Cyst of pineal gland & 0.791 & 0.818 & Schwannoma & 0.819 & 0.889 \\
    Demyelinating disease of CNS & 0.902 & 0.964 & Silent micro-hemorrhage of brain & 0.856 & 0.891 \\
    Empty sella syndrome & 0.876 & 0.900 & Spinal cord compression & 0.760 & 0.797 \\
    Encephalomalacia & 0.936 & 0.948 & Spinal stenosis & 0.854 & 0.907 \\
    Foraminal spinal stenosis & 0.851 & 0.892 & Subdural intracranial hemorrhage & 0.937 & 0.915 \\
    Glioma & 0.952 & 0.969 & Ventriculomegaly & 0.933 & 0.941 \\
    Gliosis & 0.816 & 0.871 & Watershed infarct & 0.935 & 0.909 \\
    Hemangioma of vertebral column & 0.756 & 0.917 &  & &  \\
    \midrule
    \multicolumn{4}{@{}l}{Macro-average across 37 findings} & \textbf{0.835} & \textbf{0.890} \\
    \bottomrule
  \end{tabularx}
\end{table*}

\subsection{Per-Finding Zero-Shot Results on BIND-MGH}
\label{sec:suppl_bind_perclass}
\Cref{tab:suppl_bind_perclass} breaks down the BIND-MGH zero-shot macro-AUROC of the main paper by finding for \method and the HLIP and ItemizedCLIP baselines.
\method fell furthest behind the official baselines on gliosis and schwannoma.
For gliosis, BIND-MGH's label category contains only findings named ``gliosis'', whereas related changes described in other words, such as white-matter or microvascular changes, fall under other categories, so images with gliotic changes can count as negatives.
Schwannoma is typically assessed on dedicated thin-section sequences of the internal auditory canal, which appear in only 51 of the 98{,}019 MR-RATE studies and in none of the 382 studies whose report mentions a schwannoma.
Consistent with both, the HLIP and ItemizedCLIP models trained on MR-RATE also scored low on these two findings.

\subsection{MR-RATE-cFact}
\label{sec:suppl_cfact_results}
\Cref{tab:suppl_counterfactual} lists the MR-RATE-cFact results, visualized in \cref{fig:suppl_cfact}; the benchmark construction and protocol are described in \cref{sec:suppl_cfact}.
\method reached AUROCs between 0.776 and 0.956 across the five types, whereas the contrastive baselines stayed between 0.446 and 0.653 with either official or MR-RATE-trained weights.

\begin{table}[t]
  \caption{Zero-shot AUROC per finding on BIND-MGH (4{,}257 test sessions). $n$: positive sessions. HLIP and ItemizedCLIP (Item.) are evaluated with official weights and with weights trained on MR-RATE, the training set of \method.}
  \label{tab:suppl_bind_perclass}
  \centering
  \footnotesize
  \setlength{\tabcolsep}{2.5pt}
  \begin{tabular*}{\linewidth}{@{\extracolsep{\fill}}lr*{5}{c}@{}}
    \toprule
    & & \multicolumn{2}{c}{Official} & \multicolumn{3}{c}{Trained on MR-RATE} \\
    \cmidrule(lr){3-4}\cmidrule(l){5-7}
    Finding & $n$ & HLIP & Item. & HLIP & Item. & Ours \\
    \midrule
    Astrocytoma & 193 & \textbf{0.790} & 0.751 & 0.673 & 0.668 & \underline{0.778} \\
    Atrophy & 480 & 0.749 & \underline{0.768} & 0.718 & 0.705 & \textbf{0.796} \\
    Cancer & 1{,}081 & 0.614 & \textbf{0.694} & 0.538 & 0.653 & \underline{0.693} \\
    Cyst & 273 & 0.548 & \underline{0.616} & 0.543 & 0.449 & \textbf{0.655} \\
    Edema & 430 & \textbf{0.809} & \underline{0.783} & 0.672 & 0.664 & 0.761 \\
    Enhancement & 964 & \underline{0.633} & 0.617 & 0.544 & 0.607 & \textbf{0.635} \\
    Glioblastoma & 107 & \underline{0.812} & 0.757 & 0.687 & 0.782 & \textbf{0.826} \\
    Gliosis & 149 & \textbf{0.762} & \underline{0.754} & 0.418 & 0.512 & 0.530 \\
    Hematoma & 317 & 0.576 & \underline{0.691} & 0.637 & 0.608 & \textbf{0.756} \\
    Infarct & 998 & 0.407 & \textbf{0.634} & 0.592 & 0.524 & \underline{0.612} \\
    Ischemic changes & 558 & 0.387 & 0.594 & \underline{0.604} & 0.551 & \textbf{0.647} \\
    Mass effect & 153 & \textbf{0.705} & \underline{0.670} & 0.560 & 0.562 & 0.662 \\
    Midline shift & 166 & \textbf{0.711} & \underline{0.706} & 0.666 & 0.621 & 0.690 \\
    Multiple sclerosis & 243 & \underline{0.803} & \textbf{0.842} & 0.642 & 0.559 & 0.691 \\
    Schwannoma & 47 & \underline{0.756} & \textbf{0.793} & 0.572 & 0.576 & 0.628 \\
    \midrule
    Macro & & 0.671 & \textbf{0.711} & 0.604 & 0.603 & \underline{0.691} \\
    \bottomrule
  \end{tabular*}
\end{table}

\begin{table*}[t]
  \caption{MR-RATE-cFact results, the values plotted in \cref{fig:suppl_cfact}.
  AUROC and accuracy (Acc.) for distinguishing finding statements from each type of counterfactual, on 83{,}209 pairs from 4{,}174 test studies; $n$ is the number of finding statements and the number of pairs per type.
  Accuracy uses one threshold per model; the Findings column is the share of finding statements accepted at this threshold.}
  \label{tab:suppl_counterfactual}
  \centering
  {\footnotesize
  \setlength{\tabcolsep}{0pt}
  \begin{tabularx}{\linewidth}{@{}l<{\hspace{4pt}}*{11}{Y}@{}}
    \toprule
    & \multicolumn{1}{c}{Findings} & \multicolumn{2}{c}{Existence} & \multicolumn{2}{c}{Laterality} & \multicolumn{2}{c}{Location} & \multicolumn{2}{c}{Signal} & \multicolumn{2}{c}{Size} \\
    & \multicolumn{1}{c}{\scriptsize $n=23{,}352$} & \multicolumn{2}{c}{\scriptsize $n=38{,}724$} & \multicolumn{2}{c}{\scriptsize $n=8{,}463$} & \multicolumn{2}{c}{\scriptsize $n=22{,}785$} & \multicolumn{2}{c}{\scriptsize $n=5{,}461$} & \multicolumn{2}{c}{\scriptsize $n=7{,}776$} \\
    \cmidrule(lr){2-2}\cmidrule(lr){3-4}\cmidrule(lr){5-6}\cmidrule(lr){7-8}\cmidrule(lr){9-10}\cmidrule(l){11-12}
    Method & Acc. & AUROC & Acc. & AUROC & Acc. & AUROC & Acc. & AUROC & Acc. & AUROC & Acc. \\
    \midrule[\heavyrulewidth]
    \multicolumn{12}{@{}c@{}}{Official pretrained weights} \\
    \midrule
    HLIP~\cite{hlip2026} & 0.377 & 0.557 & 0.598 & 0.572 & 0.555 & 0.566 & \underline{0.587} & 0.498 & 0.510 & 0.446 & \underline{0.529} \\
    ItemizedCLIP~\cite{itemizedclip2026} & 0.460 & \underline{0.653} & \underline{0.654} & \underline{0.650} & \underline{0.607} & \underline{0.589} & 0.584 & 0.515 & \underline{0.517} & 0.514 & 0.523 \\
    \midrule
    \multicolumn{12}{@{}c@{}}{Trained on MR-RATE} \\
    \midrule
    HLIP~\cite{hlip2026} & \underline{0.506} & 0.625 & 0.613 & 0.500 & 0.503 & 0.526 & 0.523 & \underline{0.517} & 0.511 & \underline{0.531} & 0.519 \\
    ItemizedCLIP~\cite{itemizedclip2026} & 0.497 & 0.612 & 0.607 & 0.500 & 0.500 & 0.524 & 0.518 & 0.504 & 0.497 & 0.530 & 0.513 \\
    \oursmidrule
    \rowcolor{oursgray}[0pt][0pt]
    \ourstop\oursbot\textbf{\method~(Ours)} & \textbf{0.820} & \textbf{0.928} & \textbf{0.864} & \textbf{0.778} & \textbf{0.700} & \textbf{0.776} & \textbf{0.663} & \textbf{0.956} & \textbf{0.880} & \textbf{0.859} & \textbf{0.766} \\
    \oursbottomrule
  \end{tabularx}
}

  \vspace{10pt}
  \includegraphics[width=\textwidth]{fig/fig3_v2.png}
  \captionof{figure}{Visualization of \cref{tab:suppl_counterfactual}: counterfactual zero-shot benchmark on the MR-RATE test set (MR-RATE-cFact).
  Pooled AUROC (bars, with 95\% bootstrap confidence intervals over studies) and threshold-based accuracy (diamonds) for distinguishing finding statements from each type of counterfactual.
  The threshold is set per model to maximize the balanced accuracy between all finding statements and all counterfactuals; the leftmost column shows the share of finding statements accepted at this threshold.}
  \label{fig:suppl_cfact}
\end{table*}

\subsection{Statement Set Ablation}
\label{sec:suppl_statement_ablation}
\Cref{tab:suppl_statement_ablation} evaluates the contribution of counterfactual and cross-report statements.
Excluding counterfactuals improved zero-shot classification but reduced MR-RATE-cFact AUROC across all five attributes.
This suggests that original and cross-report statements supported finding recognition but were insufficient for capturing the clinical details needed to distinguish individual attributes.
Conversely, omitting cross-report statements substantially reduced zero-shot performance despite high counterfactual AUROC.
Counterfactuals supported attribute discrimination, but their focus on variations of findings already described in each report may have limited generalization to a broader range of finding queries.
The two statement types therefore provide complementary supervision for attribute discrimination and zero-shot classification.
\begin{table*}[t]
  \caption{Effect of training statement composition on MR-RATE classification and counterfactual discrimination.
  AUROC is reported, with macro-averaging for classification.}
  \label{tab:suppl_statement_ablation}
  \centering
  \footnotesize
  \setlength{\tabcolsep}{4pt}
  \renewcommand{\arraystretch}{1.15}

  \edef\savedaboverulesep{\the\aboverulesep}
  \edef\savedbelowrulesep{\the\belowrulesep}
  \newcommand{\headerpad}{%
    \rule{0pt}{\dimexpr\ht\strutbox+\savedbelowrulesep\relax}%
  }

  \begin{tabularx}{\textwidth}{
    C{.85} C{1.4} C{1.3} |
    C{.95} C{1.35}
    C{.95} C{.95} C{.95} C{.65} C{.65}
  }
    \toprule
    \multicolumn{3}{c|}{Training statements}
    & \multicolumn{2}{c}{MR-RATE}
    & \multicolumn{5}{c}{MR-RATE-cFact}
    \\[\savedaboverulesep]

    \noalign{
      \global\aboverulesep=0pt
      \global\belowrulesep=0pt
    }
    \cmidrule(lr){1-3}
    \cmidrule(lr){4-5}
    \cmidrule(l){6-10}
    \noalign{
      \vskip-\cmidrulewidth
      \global\aboverulesep=\savedaboverulesep
      \global\belowrulesep=\savedbelowrulesep
    }

    \headerpad Original & Counterfactual & Cross-report
    & Zero-shot & \mbox{Linear probe}
    & Existence & Laterality & Location & Signal & Size \\
    \midrule

    \cmark & & \cmark
    & \textbf{0.855} & \underline{0.884}
    & 0.758 & 0.553 & 0.574 & 0.508 & 0.522 \\

    \cmark & \cmark &
    & 0.324 & 0.863
    & \textbf{0.997} & \underline{0.734} & \underline{0.772}
    & \textbf{0.961} & \underline{0.856} \\

    \cmark & \cmark & \cmark
    & \underline{0.835} & \textbf{0.890}
    & \underline{0.928} & \textbf{0.778} & \textbf{0.776}
    & \underline{0.956} & \textbf{0.859} \\

    \bottomrule
  \end{tabularx}
\end{table*}

\subsection{Effect of Text Encoder Pretraining}
\label{sec:suppl_text_encoder}
\begin{table*}[t]
  \centering
  \includegraphics[width=\textwidth]{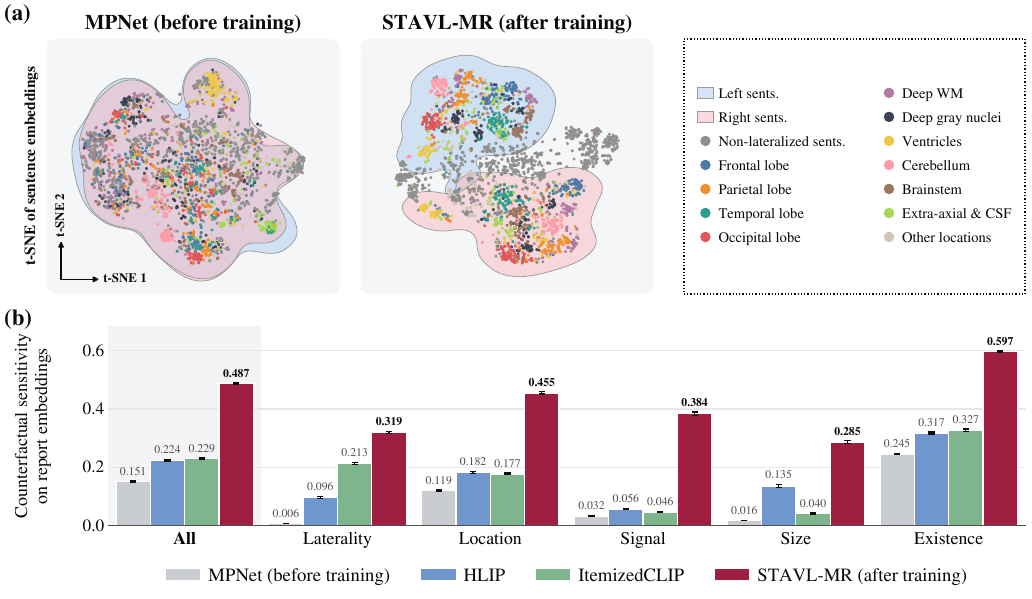}
  \captionof{figure}{Effect of Stage 1 pretraining on text embeddings.
  (a) t-SNE projections of statement embeddings from the MR-RATE test set, comparing the initial MPNet~\cite{mpnet2019} with the trained text encoder of \method.
  Colors indicate anatomical locations, shaded regions denote laterality, and gray points represent non-lateralized statements.
  (b) Counterfactual sensitivity, measured as the mean cosine distance (one minus cosine similarity) between original statements and their counterfactuals, overall and by edited attribute.
  HLIP~\cite{hlip2026} and ItemizedCLIP~\cite{itemizedclip2026} use official pretrained weights.
  Error bars indicate 95\% confidence intervals obtained by bootstrapping over studies.}
  \label{fig:suppl_text_encoder}
\end{table*}
\Cref{fig:suppl_text_encoder} examines how Stage 1 pretraining changes the statement embeddings produced by the shared text encoder $f_t$.
After pretraining, left- and right-sided statements were more clearly separated, while statements describing the same anatomical location remained grouped within each side.
Across all five attributes, \method exhibited larger cosine distances between original and counterfactual statements than the initial MPNet and the official HLIP and ItemizedCLIP encoders.
These results suggest that statement verification pretraining increased the sensitivity of text embeddings to changes in clinical meaning.

\subsection{Cross-Patient Counterfactual Examples}
\label{sec:suppl_cross_cf}
\begin{table*}[t]
  \centering
  \includegraphics[width=\textwidth]{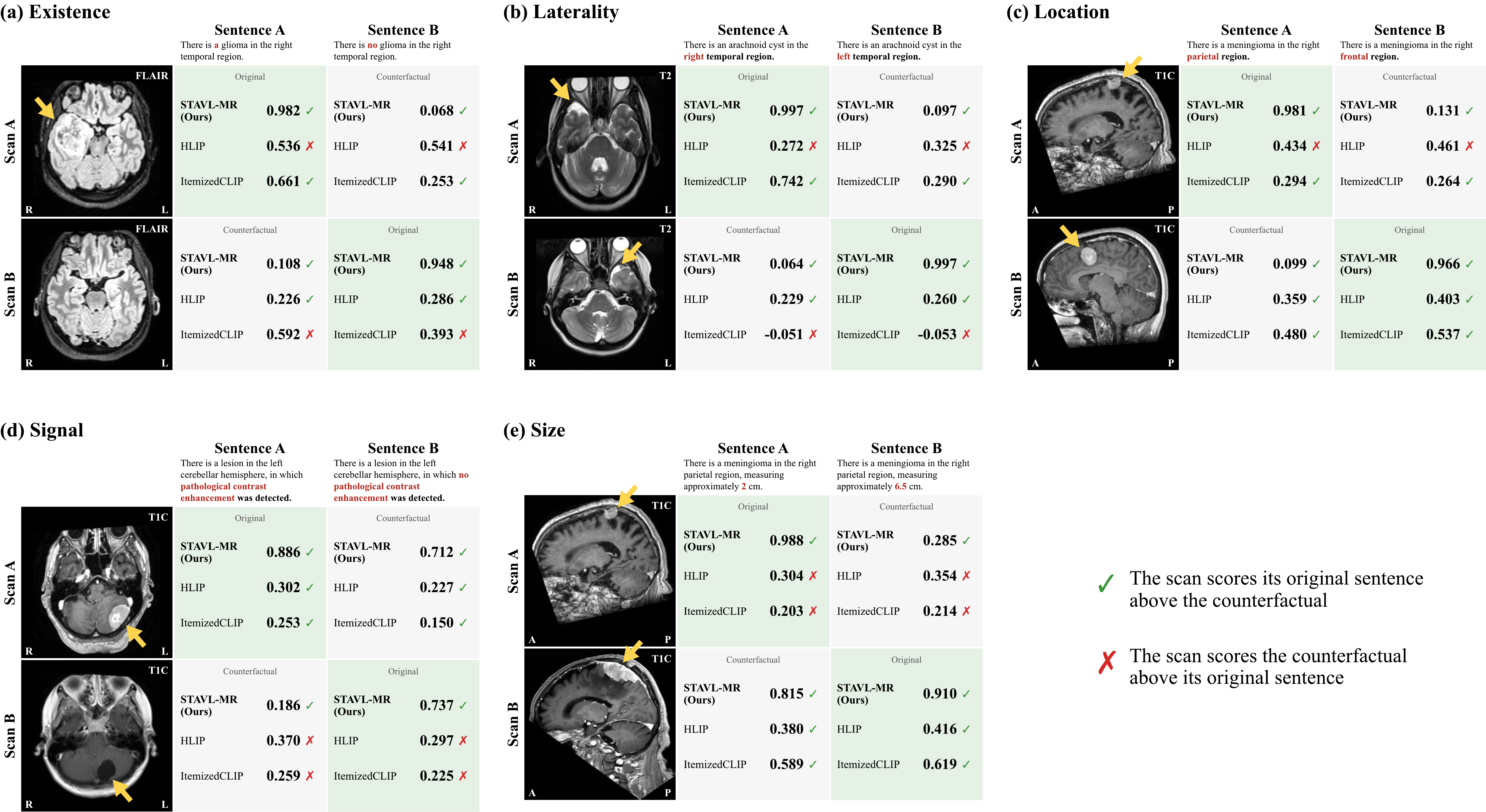}
  \captionof{figure}{Cross-patient counterfactual examples on the MR-RATE test split.
  Each panel pairs two studies whose reports differ in one attribute of the same finding: (a) existence, (b) laterality, (c) location, (d) signal, and (e) size.
  Rows are the scans and columns the two statements; the shaded cell marks each scan's own (original) statement.
  Cells give the probability $p(y_s{=}1\mid X,s)$ for \method and the cosine similarity for HLIP and ItemizedCLIP.
  \checkmark: the scan scores its original statement above the counterfactual; \texttimes: the reverse.}
  \label{fig:suppl_cross_cf}
\end{table*}

Because \method verifies free-text statements with a statement verifier, its score could in principle come from the wording of the statement rather than from the image.
To assess whether predictions depend on the image, we pair two studies from the MR-RATE test split whose statements differ in a single attribute of the same finding and score each study on both statements (\cref{fig:suppl_cross_cf}).
This gives a $2\times2$ score matrix per model, using $p(y_s{=}1\mid X,s) = \sigma\big(h(\mathbf{H}_s,\hat{\mathbf{Z}})\big)$ for \method and image-text cosine similarity for contrastive VLMs.
A prediction is considered correct when the model assigns a higher score to the study's original statement than to the other study's statement.
In each example, \method assigned a higher probability to the true statement than to its counterfactual, with the score ordering reversed for the paired study.

\subsection{Statistical Significance}
\label{sec:suppl_statistics}
To assess run-to-run variability, we report individual results and their mean and standard deviation over three runs with different random seeds in \cref{tab:suppl_seed_results}.
\begin{table*}[t]
  \caption{Zero-shot classification, linear probing, and report generation across three runs on the same 5{,}550 MR-RATE studies under the same task-specific settings.
  Classification is measured by macro-AUROC.}
  \label{tab:suppl_seed_results}
  \centering
  \footnotesize
  \setlength{\tabcolsep}{1pt}
  \renewcommand{\arraystretch}{1.15}
  \begin{tabularx}{\textwidth}{@{}l
    >{\hsize=.95\hsize\linewidth=\hsize}Y
    >{\hsize=1.15\hsize\linewidth=\hsize}Y
    *{2}{>{\hsize=.85\hsize\linewidth=\hsize}Y}
    *{5}{>{\hsize=.95\hsize\linewidth=\hsize}Y}
    *{2}{>{\hsize=1.225\hsize\linewidth=\hsize}Y}@{}}
    \toprule
    & \multicolumn{2}{c}{Classification} & \multicolumn{2}{c}{MR-RATE labeler} & \multicolumn{3}{c}{NLG metrics} & \multicolumn{4}{c}{Statement metrics} \\
    \cmidrule(lr){2-3} \cmidrule(lr){4-5} \cmidrule(lr){6-8} \cmidrule(l){9-12}
    Run & Zero-shot & {\scriptsize\mbox{Linear probe}} & CRG & F1 & BLEU-1 & BLEU-4 & METEOR & F1
    & {\scriptsize\mbox{Location\,$\uparrow$}} & {\scriptsize\mbox{Full details\,$\uparrow$}} & {\scriptsize\mbox{Counterfact.\,$\downarrow$}} \\
    \midrule
    1 & 0.835 & 0.890 & 0.470 & 0.223 & 0.483 & 0.303 & 0.260 & 0.335 & 0.193 & 0.169 & 0.252 \\
    2 & 0.836 & 0.891 & 0.473 & 0.227 & 0.471 & 0.297 & 0.257 & 0.336 & 0.191 & 0.167 & 0.256 \\
    3 & 0.839 & 0.890 & 0.469 & 0.218 & 0.478 & 0.299 & 0.257 & 0.334 & 0.191 & 0.164 & 0.241 \\
    \midrule
    \shortstack[l]{Mean\\($\pm$ std)} & \shortstack{\textbf{0.837}\\$(\pm 0.002)$} & \shortstack{\textbf{0.890}\\$(\pm 0.001)$} & \shortstack{\textbf{0.471}\\$(\pm 0.002)$} & \shortstack{\textbf{0.223}\\$(\pm 0.005)$} & \shortstack{\textbf{0.477}\\$(\pm 0.006)$} & \shortstack{\textbf{0.300}\\$(\pm 0.003)$} & \shortstack{\textbf{0.258}\\$(\pm 0.002)$} & \shortstack{\textbf{0.335}\\$(\pm 0.001)$} & \shortstack{\textbf{0.192}\\$(\pm 0.001)$} & \shortstack{\textbf{0.167}\\$(\pm 0.003)$} & \shortstack{\textbf{0.250}\\$(\pm 0.008)$} \\
    \bottomrule
  \end{tabularx}
\end{table*}

\section{Implementation Details}
\label{sec:suppl_impl}

\begin{table*}[t]
  \caption{Pretraining and downstream training settings for \method.
  AD classification uses NACC for training and ADNI for external testing.
  BCE denotes binary cross-entropy, Cox NLL denotes negative Cox partial log-likelihood, and token CE denotes token-level cross-entropy.
  Weighted BCE uses per-finding positive weights equal to the negative-to-positive count ratio, capped at 100.}
  \label{tab:suppl_training_settings}
  \centering
  \footnotesize
  \setlength{\tabcolsep}{3pt}
  \renewcommand{\arraystretch}{1.15}
  \begin{tabularx}{\linewidth}{@{}ll>{\raggedright\arraybackslash}p{2.85cm}c>{\hsize=1.25\hsize}Y>{\hsize=0.55\hsize}Y>{\hsize=0.75\hsize}Y>{\hsize=1.45\hsize}Y@{}}
    \toprule
    Training & Dataset & Task & Batch size & Learning rate & Epochs & Early stopping & Loss \\
    \midrule[\heavyrulewidth]
    Pretraining & MR-RATE & Stage 1 & 256 & $10^{-4}$ & 10 & 2 & $\mathcal{L}_{\mathrm{verify}}^{(1)}$ \\
    & MR-RATE & Stage 2 & 256 & $5\times10^{-5}$ & 10 & 2 & $\mathcal{L}_{\mathrm{align}}+\mathcal{L}_{\mathrm{verify}}^{(2)}$ \\
    \midrule
    Downstream & MR-RATE & Classification (37 findings) & 4096 & $10^{-3}$ & 30 & -- & Weighted BCE \\
    & MR-RATE & Report generation & 16 & \begin{tabular}[c]{@{}c@{}}$10^{-4}$ (connector)\\$2\times10^{-4}$ (LLM)\end{tabular} & 5 & -- & Token CE \\
    \midrule
    External
    & \begin{tabular}[c]{@{}l@{}}ADNI\\UCSF-PDGM\\UCSF-PDGM\end{tabular}
    & \begin{tabular}[c]{@{}l@{}}AD vs.\ CN classification\\IDH mutation prediction\\Glioma overall survival\end{tabular}
    & \multicolumn{2}{c}{Grid search (\cref{sec:suppl_downstream})} & 50 & --
    & \begin{tabular}[c]{@{}c@{}}BCE\\BCE\\Cox NLL\end{tabular} \\
    \bottomrule
  \end{tabularx}
\end{table*}

\Cref{tab:suppl_training_settings} summarizes the pretraining and downstream training settings for \method.
All stages are optimized with AdamW~\cite{adamw2019}.

\subsection{Preprocessing}
\label{sec:suppl_preprocessing}
\paragraph{MRI preprocessing}
Volumes are co-registered within each study and aligned to the MNI ICBM152 2009c nonlinear symmetric T1 template~\cite{icbm2009,icbm2011}.
The aligned volumes are resampled to a 1-mm isotropic MNI grid extended 70~mm inferiorly to retain the cervical spine.
The extension increases the template depth from 193 to 263 voxels.
After in-plane resizing with the aspect ratio preserved, zero-padding produces volumes of $264\times256\times256$ voxels, including one additional slice along the depth axis.
The three views are subsequently resized and padded to this common input size.
Intensities are clipped at the 0.5th and 99.5th percentiles of nonzero voxels within the original atlas extent and rescaled to $[0,1]$.
The axial, sagittal, and coronal inputs each contain five channels in the order T1, T1C, T2, FLAIR, and SWI, with missing sequences zero-filled.
The series used for each view is selected as described in \cref{sec:suppl_sequences}, and the view is obtained by permuting the spatial axes of its registered volume.

\subsection{Pretraining}
\label{sec:suppl_training}
\paragraph{Model specification}
\Cref{tab:suppl_model_configuration} presents the model notation, encoder initialization, and architectural hyperparameters.
The report resampler $g_t$, visual resampler $g_v$, and statement verifier $h$ use the same Transformer decoder architecture $D$~\cite{transformer2017}, with separate parameters.
Stage 1 jointly trains $f_t$, $g_t$, and $h$; Stage 2 freezes these modules and updates $f_v$, $W$, and $g_v$.
The visual queries are initialized from the pretrained report queries, while the Transformer blocks in $g_v$ are initialized independently.

\paragraph{Statement sampling}
Stage 1 uses up to 96 report statements per study, with report and verification statements limited to 256 tokens each.
Report latent representations for Stage 2 are precomputed using up to 64 report statements per study and 128 tokens per statement.
Verification statements in Stage 2 are limited to 256 tokens.
Verification statements are drawn from the balanced statement set (\cref{sec:suppl_pools}) with a per-study budget of 256; attribute counterfactuals are drawn together with their original statements as true-false pairs.
When the budget is exceeded, a common subsampling rate is applied to pairs and unpaired statements, with each selected pair kept intact.
The verification loss is averaged within seven loss groups (laterality, location, signal, size, finding, absence, and normal), followed by an equal average over the groups present in the minibatch, so that groups with more sampled statements do not dominate the objective.
The 37 finding labels are not used as pretraining targets.

\paragraph{Optimization}
Both pretraining stages use a weight decay of $0.05$ and cosine learning-rate decay.
Stage 1 uses a learning rate of $10^{-4}$ with 200 warm-up steps, whereas Stage 2 uses $5\times10^{-5}$ with 500 warm-up steps.
Gradient norms are clipped to $1.0$.
Training uses automatic mixed precision with bfloat16 on 8 NVIDIA H200 GPUs for Stage 1 and 16 for Stage 2.
Stage 1 processes four studies per GPU with eight gradient-accumulation steps, and Stage 2 processes 16 studies per GPU without accumulation, giving an effective batch size of 256 in both stages.
The default pretraining configuration uses a maximum of 10 epochs and an early-stopping patience of two epochs.
Checkpoints are selected based on the lowest validation loss in Stage 1 and the highest validation AUROC in Stage 2.

\paragraph{Computational cost}
\Cref{tab:suppl_compute_cost} summarizes GPU memory usage, elapsed training time, and GPU-hours for the two pretraining stages.
Training time is measured up to the selected checkpoint at epoch 10 in Stage 1 and epoch 7 in Stage 2.

\begin{table}[h]
  \caption{Computational cost of pretraining \method.}
  \label{tab:suppl_compute_cost}
  \centering
  \footnotesize
  \setlength{\tabcolsep}{3.5pt}
  \renewcommand{\arraystretch}{1.15}
  \begin{tabularx}{\linewidth}{@{}l*{4}{Y}@{}}
    \toprule
    Stage & GPUs & Memory / GPU & Total time & GPU-hours \\
    \midrule
    Stage 1 & $8\times$ H200 & 122.7\,GiB & 3.06\,h & 24.5 \\
    Stage 2 & $16\times$ H200 & 138.8\,GiB & 21.59\,h & 345.4 \\
    \bottomrule
  \end{tabularx}
\end{table}

\begin{table*}[t]
  \caption{Model notation and specifications of \method.
  Shapes omit the batch dimension.
  The decoder architecture $D$ is used in $g_t$, $g_v$, and $h$ with separate parameters for each module.}
  \label{tab:suppl_model_configuration}
  \centering
  \footnotesize
  \setlength{\tabcolsep}{4pt}
  \renewcommand{\arraystretch}{1.12}
  \begin{tabular}{@{}l@{\hspace{16pt}}ll@{}}
    \toprule
    Notation & Description & Specification \\
    \midrule
    \multicolumn{3}{@{}l}{\textit{Inputs and targets}} \\
    $X$ & Multi-sequence brain MRI study & 3 views, 5 sequence channels per view \\
    $Y$ & Radiology report paired with $X$ & Full report text \\
    $\mathcal{R}$ & Report statements used for report encoding & $\{r_1,\ldots,r_n\}$ \\
    $r_i$ & Report statement extracted from $Y$ & $r_i\in\mathcal{R}$ \\
    $\mathcal{S}$ & Study-specific statement verification set & Original, counterfactual, and cross-report statements \\
    $s$ & Statement to be verified & $s\in\mathcal{S}$ \\
    $y_s$ & Binary label of $s$ according to $Y$ & $0$ (false) or $1$ (true) \\
    \midrule
    \multicolumn{3}{@{}l}{\textit{Modules}} \\
    $f_t$ & Shared text encoder & MPNet (``all-mpnet-base-v2'')~\cite{mpnet2019} \\
    $f_v$ & Shared vision encoder & V-JEPA~2 ViT-L~\cite{vjepa22025} \\
    $D$ & Transformer decoder architecture & Two blocks \\
    $g_t$ & Report resampler & $D$ followed by layer normalization \\
    $g_v$ & Visual resampler & $D$ followed by layer normalization \\
    $h$ & Statement verifier & $D$, mean pooling, and an MLP head \\
    $W$ & Linear projection & $1024\rightarrow768$ \\
    \midrule
    \multicolumn{3}{@{}l}{\textit{Dimensions and hyperparameters}} \\
    $n$ & Number of report statements in $\mathcal{R}$ & Input-dependent \\
    $\ell$ & Number of text tokens in $s$ & Input-dependent \\
    $d_v$ & Visual feature dimension & $1024$ \\
    $d$ & Text and report embedding dimension & $768$ \\
    $m$ & Number of queries per resampler & $32$ \\
    $n_v$ & Number of visual tokens per view & $11{,}264$ ($44\times16\times16$) \\
    -- & Attention heads per block in $D$ & $12$ \\
    -- & Dropout rate in $D$ & $0.1$ \\
    \midrule
    \multicolumn{3}{@{}l}{\textit{Embedding shapes}} \\
    $\mathbf{t}_i$ & Mean-pooled embedding of report statement $r_i$ & $768$ \\
    $\mathbf{T}$ & Embeddings of the report statements & $n\times768$ \\
    $\mathbf{H}_s$ & Token embeddings of statement $s$ & $\ell\times768$ \\
    $\mathbf{Q}_t,\mathbf{Q}_v$ & Report and visual queries & $32\times768$ each \\
    $\mathbf{Z}$ & Report latent representation & $32\times768$ \\
    $\hat{\mathbf{Z}}$ & Report latent representation predicted from MRI & $32\times768$ \\
    $\mathbf{V}$ & Concatenated visual token sequence & $33{,}792\times1024$ \\
    $\tilde{\mathbf{V}}$ & Projected visual tokens & $33{,}792\times768$ \\
    \bottomrule
  \end{tabular}
\end{table*}

\subsection{Zero-Shot Evaluation}
\label{sec:suppl_zeroshot}

The following input preparation and scoring procedures apply to both MR-RATE and external zero-shot evaluation.

\paragraph{Input preparation}
For \method, the available T1, T1C, T2, FLAIR, and SWI volumes are processed with the preprocessing and channel configuration described above.
ADNI evaluation uses T1 and T2 inputs, with the unused T1C, FLAIR, and SWI channels in \method zero-filled.
BiomedCLIP~\cite{biomedclip2023} and ConceptCLIP~\cite{conceptclip2026} encode all slices from the available MRI acquisitions with their respective image processors.
The 3D contrastive baselines retain their model-specific input preparation and feature aggregation, including the multi-sequence input of brat-Multimodal~\cite{brat2026} and the VQ-VAE~\cite{vqvae2017} tokenization used by Prima~\cite{prima2026}.
RadFM~\cite{radfm2025} receives one registered volume per available sequence, resized to $512\times512\times64$ and replicated across three channels.
MedGemma~1.5~\cite{medgemma2026} receives 32 uniformly spaced axial slices from the foreground region of each available sequence, converted to RGB images and supplied jointly for each study.

\paragraph{Evaluation protocols}
For \method, each target finding is expressed as a positive statement using the template ``There is [finding].''
The statement verifier scores the prompt against the image-predicted report representation, and its sigmoid output serves as the classification score.
Contrastive baselines receive the same statements and use their image-text similarity scores.
For BiomedCLIP and ConceptCLIP, the study score is the mean of the logit-scaled image-text similarities over slices.
RadFM and MedGemma instead receive ``Is there [finding]?'', with ``Answer with yes or no only.'' appended for MedGemma.
At the first answer position, probabilities are summed over the valid capitalization and whitespace variants of the yes and no tokens, giving $q_{\mathrm{yes}}$ and $q_{\mathrm{no}}$.
Like Prima~\cite{prima2026}, we use the normalized yes/no score $q_{\mathrm{yes}}/(q_{\mathrm{yes}}+q_{\mathrm{no}})$ for AUROC computation.
Prima, HLIP~\cite{hlip2026}, and ItemizedCLIP~\cite{itemizedclip2026} are evaluated with both their official pretrained weights and the weights obtained by training on MR-RATE, using the same prompts and scoring procedure for both versions.

We evaluate 37 findings on 5,550 MR-RATE test studies and 15 findings on 4,257 BIND-MGH~\cite{bind2025} test sessions.
Official label names are used in the MR-RATE prompts.
AUROC is computed separately for each finding and macro-averaged across findings with both positive and negative examples.
On ADNI, 244 studies are evaluated for AD versus CN classification using two prompts: ``There is cerebral atrophy.'' and ``There is Alzheimer's disease.''
Each prompt is evaluated separately by binary AUROC against the diagnostic labels, with corresponding yes/no questions for generative VLMs.
BIND-MGH and ADNI are evaluated without model adaptation (\cref{sec:suppl_data}).

\subsection{Downstream Tasks}
\label{sec:suppl_downstream}
\paragraph{Downstream classification and survival prediction}
For MR-RATE label classification, a linear classifier is trained on the frozen encoder, using the mean of all visual tokens of a study as its feature, standardized with training-set statistics.
The loss is a weighted binary cross-entropy with a positive-class weight per finding equal to its negative-to-positive ratio in the training set, capped at 100.
Weight decay is selected from $\{0.01, 0.1, 1, 3, 10, 30\}$ by validation macro-AUROC, with the remaining settings in \cref{tab:suppl_training_settings}.
For external dataset tasks, we mostly follow the fine-tuning protocol of Neuro-JEPA~\cite{neurojepa2026} and report metrics for baseline models from that study when available.
For AD versus CN classification, the encoder and an attentive-pooling head are fine-tuned on NACC using T1 and T2 inputs, then evaluated on ADNI.
UCSF-PDGM~\cite{ucsfpdgm2022} uses the same adaptation procedure for IDH mutation and overall survival prediction.
The hyperparameter grid is that of Neuro-JEPA: learning rate $\in\{1.5{\times}10^{-5}, 3{\times}10^{-5}, 1.5{\times}10^{-4}\}$ with a linear warm-up over 2 epochs followed by cosine decay, weight decay $\in\{10^{-5}, 10^{-2}, 10^{-1}\}$, and global batch size $\in\{16, 32, 64\}$.
Models are trained for up to 50 epochs instead of the $\{15, 30\}$ epochs of the Neuro-JEPA grid. As in Neuro-JEPA, each run is evaluated on the validation set after every epoch; the score is the mean of AUROC and average precision for classification and the C-index for survival prediction. The test set is scored once, at the epoch and configuration with the best validation score.

\paragraph{Report generation}
Because the native token grids of \method and official HLIP are long (33{,}792 tokens per study for \method), both are mean-pooled over $2\times2\times2$ neighborhoods to about 4.2k and 4.1k tokens, respectively, fewer than the native tokens of ItemizedCLIP (8.2k; \cref{tab:suppl_rrg_tokens}).
All other encoders pass their native tokens.
For every encoder, the frozen image tokens are mapped to Qwen3-4B-Instruct~\cite{yang2025qwen3technicalreport} by the same LLaVA-style connector~\cite{llava2024}: a learned position embedding factorized over view, depth, height, and width is added to the tokens, followed by layer normalization and a two-layer MLP with GELU activation.
The language model is adapted with LoRA~\cite{hu2022lora} (rank 32, scaling factor 64), with separate learning rates for the connector and the language model (\cref{tab:suppl_training_settings}).
Models are trained for up to 5 epochs, and the checkpoint with the lowest validation loss is used for testing.
The prompt is the instruction of the official MR-RATE report generation baseline~\cite{mrrate2026}: ``Write the complete MRI findings supported by the visual evidence. Preserve both positive findings and explicit negative findings. Do not invent location details.''
Reports are generated one study at a time with greedy decoding, at most 1{,}536 new tokens, and soft 6-gram blocking to prevent repetition loops.
\begin{table}[t]
  \caption{Visual tokens per study for report generation (MR-RATE test set).
  \method and official HLIP are mean-pooled over $2\times2\times2$ neighborhoods; all other encoders use their native tokens.}
  \label{tab:suppl_rrg_tokens}
  \centering
  \footnotesize
  \setlength{\tabcolsep}{4pt}
  \begin{tabularx}{\linewidth}{@{}l*{2}{R}@{}}
    \toprule
    Encoder & Median & Range \\
    \midrule
    BrainIAC~\cite{brainiac2026} & 3 & 1--4 \\
    Triad~\cite{triad2026} & 1{,}024 & 256--1{,}280 \\
    Neuro-JEPA-B / L~\cite{neurojepa2026} & 1{,}728 & 0--1{,}728 \\
    NeuroVFM~\cite{neurovfm2026} & 1{,}774 & 322--5{,}890 \\
    brat~\cite{brat2026} & 64 & 64 \\
    Prima~\cite{prima2026} & 18 & 12--40 \\
    HLIP~\cite{hlip2026} (official, pooled) & 4{,}118 & 590--14{,}114 \\
    HLIP (MR-RATE) & 10{,}978 & 1{,}570--37{,}634 \\
    ItemizedCLIP~\cite{itemizedclip2026} & 8{,}233 & 1{,}177--34{,}105 \\
    \midrule
    \method (pooled) & 4{,}224 & 4{,}224 \\
    \bottomrule
  \end{tabularx}
\end{table}

\subsection{Grad-CAM Visualization}
\label{sec:suppl_gradcam}
\Cref{fig:visualization_analysis} of the main paper uses token-level Grad-CAM~\cite{selvaraju2017gradcam}.
Given an MRI study $X$, a statement $s$, and visual tokens $\mathbf{A}\in\mathbb{R}^{N\times C}$, let $z(X,s)$ be the score that is differentiated; the channel weights are $\alpha_c=\frac{1}{N}\sum_i\partial z(X,s)/\partial A_{ic}$ and the map is $M_i=\mathrm{ReLU}\big(\sum_c\alpha_c A_{ic}\big)$.
For \method, $z(X,s)$ is the verifier logit $h(\mathbf{H}_s,\hat{\mathbf{Z}})$, so that $\phi(X,s)=\sigma(z(X,s))$, and $\mathbf{A}=\tilde{\mathbf{V}}$ (\cref{eq:latent_prediction}), the projected tokens of all three views.
The sagittal and coronal maps are resampled onto the axial token grid and averaged with the axial map, giving one map per statement that is shared by all sequences.
For HLIP and ItemizedCLIP, $z(X,s)=\phi(X,s)$ is the image-text cosine similarity, and $\mathbf{A}$ is the output of the first normalization layer of the last attention block, excluding non-spatial prefix tokens.
All maps are linearly interpolated to the $264\times256\times256$ input volume.
Each model's maps are divided by the 99th percentile of the positive values of its map for the original statement over the whole volume and clipped to $[0,1]$; the counterfactual maps use the same divisor, so a value of 1 marks evidence as strong as the strongest 1\% of the original statement's evidence.
The overlay runs from yellow (0) to red (1) with opacity 0.7 times the scaled value, so regions without evidence show the unaltered MRI.

\section{Datasets}
\label{sec:suppl_data}
\Cref{tab:suppl_datasets} summarizes the datasets, MRI sequences, and task-specific splits used in this study.
MR-RATE~\cite{mrrate2026} uses its official splits, and external evaluation follows the data partitions in Neuro-JEPA~\cite{neurojepa2026}.
Pretraining and report generation exclude 14 training studies without usable extracted report statements; these studies are retained for downstream classification.
For Alzheimer's disease (AD) versus cognitively normal (CN) classification, downstream training and validation use NACC~\cite{Beekly2004}, with ADNI~\cite{adni2010} reserved for external testing, as in Neuro-JEPA~\cite{neurojepa2026}.
\begin{table*}[t]
  \caption{Datasets and task-specific splits used for pretraining and evaluation.
  Counts refer to MRI studies after preprocessing and task-specific filtering; UCSF-PDGM contains one study per patient.
  MRI sequences specify the input channels used by \method, with unavailable sequences zero-filled.
  Dashes indicate splits not used for the listed task.}
  \label{tab:suppl_datasets}
  \centering
  \footnotesize
  \setlength{\tabcolsep}{3pt}
  \renewcommand{\arraystretch}{1.15}
  \begin{tabularx}{\textwidth}{@{}>{\raggedright\arraybackslash}p{.14\textwidth}>{\raggedright\arraybackslash}p{.15\textwidth}>{\raggedright\arraybackslash}p{.21\textwidth}rrr>{\raggedright\arraybackslash}X@{}}
    \toprule
    Task & Dataset & MRI sequences & Train & Val. & Test & Annotations \\
    \midrule
    \multicolumn{7}{@{}l}{\textit{Pretraining}} \\
    \addlinespace[2pt]
    Stages 1 and 2 & MR-RATE~\cite{mrrate2026} & T1, T1C, T2, FLAIR, SWI & 88{,}568 & 3{,}764 & -- & Reports and binary statement labels \\
    \midrule
    \multicolumn{7}{@{}l}{\textit{Zero-shot evaluation}} \\
    \addlinespace[2pt]
    Classification & MR-RATE & T1, T1C, T2, FLAIR, SWI & -- & -- & 5{,}550 & 37 finding labels \\
    & BIND-MGH~\cite{bind2025} & T1, T1C, T2, FLAIR, SWI & -- & -- & 4{,}257 & 15 finding labels \\
    & ADNI~\cite{adni2010} & T1, T2 & -- & -- & 244 & AD / CN \\
    \addlinespace[2pt]
    Counterfactual verification & MR-RATE-cFact & T1, T1C, T2, FLAIR, SWI & -- & -- & 4{,}174 & Statement pairs covering five clinical attributes \\
    \midrule
    \multicolumn{7}{@{}l}{\textit{Downstream evaluation}} \\
    \addlinespace[2pt]
    Classification & MR-RATE & T1, T1C, T2, FLAIR, SWI & 88{,}582 & 3{,}764 & 5{,}550 & 37 finding labels \\
    & NACC~\cite{Beekly2004} & T1, T2 & 3{,}002 & 1{,}007 & -- & AD / CN \\
    & ADNI & T1, T2 & -- & -- & 244 & AD / CN \\
    & UCSF-PDGM~\cite{ucsfpdgm2022} & T1, T1C, T2, FLAIR, SWI & 246 & 124 & 125 & IDH mutation status \\
    \addlinespace[2pt]
    Survival prediction & UCSF-PDGM & T1, T1C, T2, FLAIR, SWI & 245 & 124 & 125 & Survival time and event status \\
    \addlinespace[2pt]
    Report generation & MR-RATE & T1, T1C, T2, FLAIR, SWI & 88{,}568 & 3{,}764 & 5{,}550 & Radiology reports \\
    \bottomrule
  \end{tabularx}
\end{table*}

\begin{table}[t]
  \caption{The 37 MR-RATE pathology labels, by MR-RATE's pathophysiological group, with the number of positive studies in the training (88{,}582 labeled studies) and test (5{,}550) splits.}
  \label{tab:suppl_mrrate_labels}
  \centering
  \scriptsize
  \setlength{\tabcolsep}{3pt}
  \begin{tabular*}{\linewidth}{@{\extracolsep{\fill}}llrr@{}}
    \toprule
    Group & Pathology & Train & Test \\
    \midrule
    Cerebrovascular & Cerebral infarction & 3{,}363 & 238 \\
     & Cerebral hemorrhage & 2{,}147 & 165 \\
     & Lacunar infarct & 1{,}839 & 128 \\
     & Silent micro-hemorrhage of brain & 1{,}503 & 78 \\
     & Cavernous hemangioma & 553 & 38 \\
     & Subdural intracranial hemorrhage & 371 & 35 \\
     & Intracranial aneurysm & 389 & 19 \\
     & Watershed infarct & 226 & 9 \\
    \midrule
    Neoplastic & Metastatic malignant neoplasm to brain & 3{,}094 & 170 \\
     & Intracranial meningioma & 1{,}523 & 87 \\
     & Glioma & 444 & 35 \\
     & Pituitary adenoma & 339 & 11 \\
     & Schwannoma & 258 & 22 \\
    \midrule
    Neurodegenerative & Cerebral atrophy & 12{,}895 & 808 \\
     & Ventriculomegaly & 9{,}998 & 623 \\
     & Cerebellar degeneration & 2{,}294 & 157 \\
    \midrule
    Spinal & Herniation of nucleus pulposus & 913 & 42 \\
     & Spinal cord compression & 546 & 32 \\
     & Foraminal spinal stenosis & 399 & 21 \\
     & Spinal stenosis & 368 & 10 \\
     & Hemangioma of vertebral column & 188 & 8 \\
    \midrule
    Cystic / \\developmental & Arachnoid cyst & 3{,}137 & 194 \\
     & Cyst of pineal gland & 1{,}353 & 72 \\
     & Cave of septum pellucidum & 1{,}169 & 77 \\
     & Mega cisterna magna & 1{,}150 & 71 \\
     & Chiari malformation & 406 & 22 \\
     & Rathke's pouch cyst & 319 & 12 \\
     & Choroid plexus cyst & 285 & 16 \\
     & Lipoma of brain & 160 & 9 \\
    \midrule
    Infectious & Mastoiditis & 2{,}622 & 144 \\
     & Chronic mastoiditis & 1{,}484 & 82 \\
    \midrule
    Inflammatory & Demyelinating disease of CNS & 2{,}800 & 98 \\
    \midrule
    Unspecific & Gliosis & 31{,}525 & 1{,}956 \\
     & Cerebral edema & 4{,}275 & 296 \\
     & Encephalomalacia & 2{,}171 & 117 \\
    \midrule
    Not grouped & Empty sella syndrome & 3{,}359 & 232 \\
     & Hyperostosis of skull & 480 & 30 \\
    \bottomrule
  \end{tabular*}
\end{table}

\subsection{MR-RATE}
\label{sec:suppl_mrrate}
\paragraph{Report preprocessing}
Each report, comprising the technique, clinical information, findings, and impression, is rewritten by Qwen3.8-27B~\cite{qwen382026} with medium reasoning effort as a list of short, self-contained statements (\cref{sec:suppl_prompts}).
Positive findings (\emph{finding} statements) are written as ``There is/are \ldots'' in the report's own words, whereas negative findings (\emph{absence} statements) and normal descriptions (\emph{normal} statements) keep the report's wording.
Comparisons with prior examinations, recommendations, and remarks on image quality are removed, and doubted diagnoses are written as ``possible X''.
Each positive finding is written at four levels of detail.
Level $l=0$ is the original full statement, $l=1$ removes sequence and signal words, $l=2$ further removes measurements and size words, and $l=3$ keeps only the finding, without side or location.
Negative and normal statements have only level $l=0$.
Higher-level statements that are exact repeats are removed, giving 3{,}514{,}183 report statements.
The statements of the training split all serve as the study's own statements in training (\cref{tab:suppl_statement_statistics}).
Statements about anatomy that the defaced, atlas-extended volumes do not show, namely the globes and orbits, nasal cavity, maxillary sinus, oral cavity, and the spine below the cervical levels, are removed together with all levels of the same finding before the counterfactual and cross-report statements are built (\cref{sec:suppl_statements}) and before forward grading (\cref{sec:suppl_statement_metrics}), which leaves 3{,}232{,}596 statements.

\paragraph{MR-RATE labels}
We use the 37 binary pathology labels released with MR-RATE~\cite{mrrate2026} (\cref{tab:suppl_mrrate_labels}), which were produced by the dataset's own report labeler (Qwen3.5-35B-A3B~\cite{qwen352026}). We use the same labeler to evaluate report generation for the MR-RATE labels.
\begin{table*}[t]
  \caption{Labels of the cross-report candidates before filtering.
  Each study receives 512 candidates drawn from other training reports, labeled true, false, or uncertain against the study's own report.
  Uncertain candidates are discarded and not shown.}
  \label{tab:suppl_cross_labels}
  \centering
  \footnotesize
  \setlength{\tabcolsep}{3pt}
  \renewcommand{\arraystretch}{1.15}
  \begin{tabularx}{\linewidth}{@{}>{\raggedright\arraybackslash}Xc*{6}{r}@{}}
    \toprule
    & & \multicolumn{2}{c}{Train} & \multicolumn{2}{c}{Validation} & \multicolumn{2}{c}{Test} \\
    \cmidrule(lr){3-4}\cmidrule(lr){5-6}\cmidrule(l){7-8}
    Candidate type & Quota & True & False & True & False & True & False \\
    \midrule
    C1 Finding in a structure the report calls normal & 15\% & 12{,}517 & 6{,}357{,}168 & 501 & 272{,}911 & 707 & 397{,}516 \\
    C2 Finding the report negates & 10\% & 16{,}231 & 1{,}583{,}981 & 685 & 64{,}462 & 893 & 92{,}437 \\
    C3 Same finding and location & 20\% & 1{,}703{,}433 & 1{,}066{,}856 & 68{,}649 & 46{,}014 & 104{,}425 & 66{,}936 \\
    C4 Normal or absence statement & 20\% & 4{,}636{,}971 & 2{,}350{,}508 & 199{,}185 & 96{,}073 & 289{,}489 & 145{,}758 \\
    C5 Vocabulary finding & 15\% & 99{,}618 & 10{,}190{,}655 & 3{,}917 & 438{,}788 & 6{,}057 & 646{,}821 \\
    C6 Negated vocabulary finding & 20\% & 12{,}301{,}411 & 356{,}723 & 529{,}131 & 14{,}197 & 779{,}067 & 22{,}224 \\
    \midrule
    Total & 100\% & 18{,}770{,}181 & 21{,}905{,}891 & 802{,}068 & 932{,}445 & 1{,}180{,}638 & 1{,}371{,}692 \\
    \bottomrule
  \end{tabularx}
\end{table*}

\subsection{MRI Sequence Selection}
\label{sec:suppl_sequences}
A brain MRI study is a set of sequences rather than a single image.
A typical study holds several T1-weighted series before and after contrast, axial or sagittal 2D stacks next to a 3D volume, reformats, projections, and angiography, named differently across vendors and sites.
Each study is assigned five input sequences (T1, T1C, T2, FLAIR, and SWI), and the channels of sequences that the study lacks are left empty.
For each sequence, we select one primary series that serves all three views if it comes from a 3D acquisition that is inversion-prepared or has voxels of at most 1.5\,mm.
Otherwise, because reslicing thick 2D slices blurs the other planes, each view outside its acquisition plane uses the thinnest series of the same sequence acquired in that plane, or the resliced primary series if there is none.
Selection uses the DICOM header fields of each series and, for contrast only, the technique section of the report.

\paragraph{Presence and contrast}
Whether a sequence is present is decided by the existing series themselves.
The report decides only whether contrast was given.
A T1C slot exists when the technique names a contrast agent or a post-contrast acquisition, and the study has at least one T1-weighted series.

\paragraph{Candidate filtering}
Before ranking, series that are not primary brain acquisitions are removed.
These include projections and reformats, secondary reconstructions of the same acquisition, MR angiography and venography, exact pixel duplicates, and stacks that cover too little of the brain.
For the last criterion, every series is registered to the MNI ICBM152 2009c nonlinear symmetric T1 template~\cite{icbm2009,icbm2011} and kept only if it covers at least 80\% of the template brain mask, which removes non-brain series.

\paragraph{T1 and T1C}
Without contrast, T1 is the best T1-weighted series on a quality ladder: a 3D inversion-prepared acquisition (MPRAGE and its vendor equivalents), then a 3D acquisition with voxels of at most 1.5\,mm, then an axial stack, and finally the earliest series.
With contrast, the assignment of pre- and post-contrast series is difficult because MR-RATE does not label images with contrast.
We therefore assign them by explicit evidence, in order:
(i) a post-contrast marker in the series description or image type, preferring a marked 3D acquisition over an axial one;
(ii) two 3D acquisitions of the same shape within 2\,h, or of the same in-plane geometry and voxel size within 1\,h, where the earlier is pre-contrast and the later post-contrast;
(iii) a single 3D acquisition that the technique names as post-contrast.
When none of these applies, the study is sent to manual review.
Series used for the other views must agree with the pre/post-contrast assignment of the primary series.

\paragraph{T2 and FLAIR}
A 3D acquisition is preferred when available.
Otherwise, a candidate must cover the head, with a through-plane extent above 150\,mm.
Axial stacks are preferred over other planes, and remaining ties are broken by the gradient-magnitude correlation with the selected T1 inside the brain mask in template space.

\paragraph{SWI}
The magnitude series with the most slices, and then the thinnest spacing, is selected.
The minimum-intensity projection is used only when it is the only SWI series.

\paragraph{Review and coverage}
The T1 and T1C assignments of 2{,}490 flagged studies were reviewed by a physician.
Over the 98{,}019 MR-RATE studies, the selection fills T1 in 98.4\%, T2 in 98.3\%, FLAIR in 94.3\%, SWI in 65.8\%, and T1C in 33.1\% of studies, and no study uses the same series for T1 and T1C. In 46.8\% of studies, at least one view comes from a series other than the primary one.
All series used are then registered and resampled as described in \cref{sec:suppl_preprocessing}.

\subsection{External Datasets}
\label{sec:suppl_external}

\paragraph{BIND-MGH}
The Brain Imaging and Neurophysiology Dataset (BIND)~\cite{bind2025} provides clinical brain MRI sessions. Neuro-JEPA defined BIND-MGH as the studies from the Massachusetts General Hospital with finding labels.
We use it only for zero-shot classification on its test split of 4{,}257 sessions from 2{,}336 patients.
The 15 labels and their numbers of positive sessions are shown in \cref{tab:suppl_bind_perclass}.

\paragraph{NACC and ADNI}
The National Alzheimer's Coordinating Center (NACC)~\cite{Beekly2004} database collects MRI from the Alzheimer's Disease Research Centers.
It provides 3{,}002 training and 1{,}007 validation scans for AD versus CN classification, of which about 20\% and 23\% are AD.
The Alzheimer's Disease Neuroimaging Initiative (ADNI)~\cite{adni2010} serves only as the external test set, with 244 scans from the ADNI1 subset (124 AD and 120 CN) used both for zero-shot and fine-tuned evaluation.

\paragraph{UCSF-PDGM}
The University of California San Francisco Preoperative Diffuse Glioma MRI dataset (UCSF-PDGM)~\cite{ucsfpdgm2022} contains one preoperative multi-sequence MRI study per patient.
The 495 patients with labels are split into 246 training, 124 validation, and 125 test patients, of whom 55, 22, and 26 have an IDH mutation.
Overall survival prediction uses the same split, without one training patient whose survival time is missing.

\section{Statement Sets and Statement Metrics}
\label{sec:suppl_statements}
\begin{table*}[t]
  \caption{Statement pools on MR-RATE before training-time sampling.
  (a) Report and counterfactual statements, with counterfactuals by clinical attribute; each counterfactual forms a pair with its source statement, and an existence counterfactual negates a report finding.
  (b) Training cross-report statements by label (88{,}568 studies), and expected true and false statements drawn per epoch for each statement class.
  (c) Expected statements drawn per image (one MRI study) and epoch in the training set, by source.
  (b) and (c) are before the per-study budget.
  Study counts are unique within each row and may overlap across rows; statement counts are study-statement instances.}
  \label{tab:suppl_statement_statistics}
  \centering
  \footnotesize
  \setlength{\tabcolsep}{5pt}
  \renewcommand{\arraystretch}{1.0}

  \begin{tabularx}{\linewidth}{@{}>{\raggedright\arraybackslash}p{3.8cm}*{6}{Y}@{}}
    \toprule
    \multicolumn{7}{@{}l}{\textbf{(a) Statement pools}} \\
    \addlinespace[3pt]
    & \multicolumn{2}{c}{Train} & \multicolumn{2}{c}{Validation} & \multicolumn{2}{c}{Test} \\
    \cmidrule(lr){2-3}\cmidrule(lr){4-5}\cmidrule(l){6-7}
    Statement source & Studies & Statements & Studies & Statements & Studies & Statements \\
    \midrule
    Report statements         & 88{,}568 & 3{,}192{,}184 & 3{,}764 & 131{,}766 & 5{,}550 & 193{,}266 \\
    Counterfactual statements & 67{,}763 & 2{,}123{,}096 & 2{,}792 & 81{,}710 & 4{,}174 & 126{,}952 \\
    \quad Existence  & 62{,}652 & 644{,}139 & 2{,}539 & 24{,}449 & 3{,}856 & 38{,}487 \\
    \quad Laterality & 44{,}906 & 279{,}576 & 1{,}772 & 10{,}560 & 2{,}773 & 16{,}650 \\
    \quad Location   & 55{,}463 & 731{,}978 & 2{,}267 & 28{,}455 & 3{,}350 & 44{,}236 \\
    \quad Signal     & 34{,}082 & 308{,}990 & 1{,}320 & 11{,}621 & 1{,}992 & 17{,}828 \\
    \quad Size       & 36{,}157 & 158{,}413 & 1{,}523 & 6{,}625 & 2{,}249 & 9{,}751 \\
    \midrule
    Total                     & 88{,}568 & 5{,}315{,}280 & 3{,}764 & 213{,}476 & 5{,}550 & 320{,}218 \\
    \bottomrule
  \end{tabularx}

  \vspace{7pt}
  \begin{minipage}[t]{0.48\linewidth}
  \begin{tabularx}{\linewidth}[t]{@{}>{\raggedright\arraybackslash}X*{2}{r}@{}}
    \toprule
    \multicolumn{3}{@{}l}{\textbf{(b) Training set}} \\
    \addlinespace[3pt]
    & True & False \\
    \midrule
    Cross-report pool & 17{,}124{,}577 & 21{,}866{,}681 \\
    \midrule
    \multicolumn{3}{@{}l}{\textit{Per-epoch sample by statement class}} \\
    Laterality & 279{,}576 & 279{,}576 \\
    Location   & 731{,}978 & 731{,}978 \\
    Signal     & 308{,}990 & 308{,}990 \\
    Size       & 158{,}413 & 158{,}413 \\
    Finding    & 2{,}618{,}286 & 2{,}618{,}286 \\
    Absence    & 1{,}144{,}099 & 1{,}144{,}099 \\
    Normal     & 2{,}169{,}292 & 2{,}169{,}292 \\
    \midrule
    Total      & 7{,}410{,}634 & 7{,}410{,}634 \\
    \bottomrule
  \end{tabularx}
  \end{minipage}\hfill
 \begin{minipage}[t]{0.48\linewidth}
  \begin{tabularx}{\linewidth}[t]{@{}>{\raggedright\arraybackslash}Xr@{}}
    \toprule
    \multicolumn{2}{@{}l}{\textbf{(c) Per-epoch sample per image}} \\
    \addlinespace[3pt]
    Statement source & Statements \\
    \midrule
    Report statements         & 50.39 \\
    Counterfactual statements & 23.96 \\
    Cross-report statements   & 92.99 \\
    \midrule
    Total                     & 167.34 \\
    \bottomrule
  \end{tabularx}
  \end{minipage}
\end{table*}

The statement sets are built offline from the preprocessed reports (\cref{sec:suppl_mrrate}).
Qwen3.8-27B~\cite{qwen382026} receives 11 requests per study, five for counterfactual statements and six for cross-report statements, with thinking disabled and greedy decoding.

\subsection{Counterfactual Statements}
\label{sec:suppl_cf_statements}
Each request receives the study's numbered report statements, the restatements of its findings for individual sequences, and the list of available sequences.
The model writes test sentences that change one kind of detail in one finding (\cref{sec:suppl_prompts}):
\begin{itemize}
  \item \emph{Laterality}: the side, the more affected side, or the direction of a shift is flipped.
  \item \emph{Location}: the finding is moved to a neighboring or a distant location where the same kind of finding can occur, excluding anatomically implausible sites.
  \item \emph{Signal}: the signal direction or the presence of enhancement is flipped, or the finding is moved to another available and plausible sequence.
  \item \emph{Size}: a measurement is changed by at least a factor of 1.5, a size word is swapped for one of clearly different size, or a size comparison is reversed.
  \item \emph{Existence}: the finding is stated as absent, once with and once without its location.
\end{itemize}
Each test sentence is labeled true or false against the whole report, so that an edit that describes another reported finding is labeled true.
Accepted laterality and location edits are copied to the $l=1$ and $l=2$ levels of the same finding with the same replacement.
Edits labeled false form the counterfactual statements.

\subsection{Cross-Report Statements}
\label{sec:suppl_cross}
From the statements of other training reports, 512 candidates per study are selected by rule in six types (\cref{tab:suppl_cross_labels}).
Four types are matched to the study's own report:
\begin{itemize}
  \item \emph{C1}: a finding in an anatomical structure that the report describes as normal.
  \item \emph{C2}: a finding that the report negates.
  \item \emph{C3}: a finding that the report states, with the same name and location.
  \item \emph{C4}: a normal or absence statement about a structure or finding that the report mentions, or a normal statement about the whole study.
\end{itemize}
The other two are drawn independently of the report:
\begin{itemize}
  \item \emph{C5}: a finding statement about a finding name drawn from the finding vocabulary.
  \item \emph{C6}: such a finding statement rewritten as a negation.
\end{itemize}
Each type is given a quota, and a type that a study cannot fill passes its slots to C5 and C6.
C5 and C6 draw finding names from the 500 most frequent names of a curated finding vocabulary, with sampling weight proportional to the square root of occurrences. Hedged true candidates of C1, C2, and C3 are removed. In addition, C6 candidates with size, signal, or sequence words are removed, since negating such a detailed sentence mixes true and false parts.
Each type is labeled true, false, or uncertain against the study's report with its own instructions (\cref{sec:suppl_prompts}), and a finding that the report does not mention is treated as absent. 
Uncertain candidates are discarded.

\subsection{Balanced Statement Set}
\label{sec:suppl_pools}
Statements are balanced to prevent the model from learning text-only shortcuts to truthfulness. Statements are grouped by linguistic form into findings (``There is/are \ldots''), absences (``No \ldots'', ``There is no \ldots'', ``Without \ldots''), and other normal statements, and each form is further split by phrasing and by whether a side is named.
Within each group, the study's own report statements fill the true slots first, true cross-report statements fill the remaining true slots, and false statements are drawn to match. \Cref{tab:suppl_statement_statistics} summarizes the resulting statement pools by source and the original-counterfactual pairs by clinical attribute for the training, validation, and test splits, with cross-report statements and the balanced per-epoch sample shown for the training set.
The sampling rates are computed from the training totals so that true and false statements are equally frequent over the dataset, and the same rates are applied to the validation and test splits.
The statements of each training study are redrawn every epoch, whereas validation and test use a fixed seed.
On average, a training study contributes 167 statements per epoch before the per-study budget of 256 is applied (\cref{sec:suppl_training}).

\subsection{MR-RATE-cFact}
\label{sec:suppl_cfact}
MR-RATE-cFact pairs each $l=0$ finding statement of the held-out MR-RATE test split with its counterfactual statements of all five types (\cref{sec:suppl_cf_statements}), giving 83{,}209 pairs from the 4{,}174 studies with at least one counterfactual and 23{,}352 distinct finding statements (\cref{tab:suppl_cfact_counts}).

\paragraph{Protocol}
Each model provides a score $\phi(X,s)$ for an image $X$ and a free-text statement $s$.
For \method, $\phi(X,s)=p(y_s{=}1\mid X,s)=\sigma\big(h(\mathbf{H}_s,\hat{\mathbf{Z}})\big)$, the statement verifier applied to the report latent predicted from the image; contrastive models use the cosine similarity between their image and text embeddings.
For each counterfactual type $a$, $\mathcal{S}'_a$ is the set of counterfactual statements of type $a$ and $\mathcal{S}_a$ the set of finding statements they were generated from, each scored with the image of its own study.
$\mathrm{AUROC}_a=\Pr\big(\phi(X_s,s)>\phi(X_{s'},s')\big)$ over $s\in\mathcal{S}_a$ and $s'\in\mathcal{S}'_a$ is pooled over all test studies, with 95\% confidence intervals from 300 bootstrap resamples of studies.
Each model has a single threshold $\tau^\star$ that maximizes the balanced accuracy (Youden's $J$) between $\mathcal{S}=\bigcup_a\mathcal{S}_a$ and $\mathcal{S}'=\bigcup_a\mathcal{S}'_a$.
At $\tau^\star$, we report the accuracy on $\mathcal{S}_a\cup\mathcal{S}'_a$ for each type and the share of $\mathcal{S}$ accepted.
Results are reported in \cref{sec:suppl_cfact_results}.
\begin{table}[t]
  \caption{MR-RATE-cFact statistics by counterfactual type: studies, finding statements with at least one counterfactual of the type ($\mathcal{S}_a$), and counterfactual statements ($\mathcal{S}'_a$, one per pair). A negation shared by two findings of a study is counted once per finding.
  Counterfactuals are written from the report after the anatomy filter (\cref{sec:suppl_mrrate}).}
  \label{tab:suppl_cfact_counts}
  \centering
  \footnotesize
  \setlength{\tabcolsep}{4pt}
  \begin{tabularx}{\linewidth}{@{}l*{3}{R}@{}}
    \toprule
    Type & Studies & Findings & Counterfactuals \\
    \midrule
    Existence  & 3{,}856 & 19{,}836 & 38{,}724 \\
    Laterality & 2{,}773 & 8{,}442 & 8{,}463 \\
    Location   & 3{,}354 & 13{,}605 & 22{,}785 \\
    Signal     & 1{,}978 & 4{,}740 & 5{,}461 \\
    Size       & 2{,}248 & 4{,}487 & 7{,}776 \\
    \midrule
    Total      & 4{,}174 & 23{,}352 & 83{,}209 \\
    \bottomrule
  \end{tabularx}
\end{table}

\subsection{Statement Metrics}
\label{sec:suppl_statement_metrics}
\paragraph{LLM judge}
Statement metrics evaluate generated reports at the level of individual statements.
An LLM judge grades each statement against a reference report as true if the report states it or it follows from the report, false if the report contradicts it, and uncertain otherwise; a statement counts as stated only when it is graded true.
Grading runs in both directions: the statements of the ground-truth report are graded against the generated report (forward), and the sentences of the generated report are graded against the ground-truth report (reverse); in addition, the counterfactuals of the ground-truth findings are graded against the generated report (\cref{sec:suppl_prompts}).
All 5{,}550 test studies are graded with Qwen3.8-27B~\cite{qwen382026} as the judge, with thinking at medium reasoning effort.
The first attempt uses greedy decoding; a response that is not valid is retried with sampling (temperature 1.0, top-$p$ 0.95).

\paragraph{Metrics}
\begin{itemize}
  \item \emph{Recall} $R$, \emph{precision} $P$, and \emph{F1} $=2PR/(P+R)$ measure findings regardless of their details, analogous to multi-label classification over all findings named in the reports rather than a fixed label set. $R$ is the fraction of ground-truth findings that the generated report states; $P$ is the fraction of generated sentences stating a finding that the ground-truth report also describes.
  \item \emph{Location} is the fraction of ground-truth findings whose finding and location are correctly stated in the generated report.
  \item \emph{Full details} is the fraction of ground-truth findings stated with every detail of the ground-truth sentence (side, location, size, signal, and sequence).
  \item \emph{Counterfactual rate} is the fraction of ground-truth findings for which the generated report states any of the finding's counterfactuals (\cref{sec:suppl_cf_statements}):
  \begin{equation*}
    \frac{\#\,\text{ground-truth findings stated as a counterfactual}}{\#\,\text{ground-truth findings}}.
  \end{equation*}

\end{itemize}

\paragraph{Forward grading}
The finding statements of the ground-truth report, at all levels and after the anatomy filter (\cref{sec:suppl_mrrate}), are graded against the generated report.

\paragraph{Reverse grading}
The generated report is split into sentences, and each sentence is graded against the findings section of the original ground-truth report.

\paragraph{Counterfactual grading}
The counterfactuals of the full ground-truth finding statements ($l=0$) are graded against the generated report.
An attribute counterfactual (laterality, location, signal, or size) is graded true only if the generated report states the edited detail.
Existence counterfactuals, the negations of the findings, are graded in a separate pass in which silence is not treated as absence: a negation is true only if the generated report \emph{explicitly} states that the finding is absent or that its structure is normal.

\section{Prompts}
\label{sec:suppl_prompts}
All LLM prompts will be publicly released as JSON files 
along with the code, with one file per request type:
\begin{itemize}\raggedright
  \item Report preprocessing: \texttt{report\_split.json}.
  \item Counterfactual statements: \texttt{counterfactual\_G*.json} for laterality (G1), location (G2), signal (G3), size (G4), and existence (G5).
  \item Cross-report labeling: \texttt{cross\_C*.json} for the candidate types C1 to C6 (\cref{sec:suppl_cross}).
  \item Statement grading: \texttt{grade\_forward.json}, \texttt{grade\_reverse.json}, and \texttt{grade\_negation.json}.
\end{itemize}
Each file holds the full system prompt sent to Qwen3.8-27B~\cite{qwen382026}, including its examples, together with the decoding settings and a description of the user message.
The counterfactual and cross-report prompts include the shared header that precedes each task.

\end{document}